\pdfoutput=1
\documentclass[10pt,twocolumn,letterpaper]{article}

\usepackage[pagenumbers]{cvpr}

\usepackage{url}
\usepackage{amsmath,amssymb,amsfonts}
\usepackage{array}
\usepackage{colortbl}
\usepackage{multirow}
\usepackage{microtype}

\definecolor{stereobg}{RGB}{235,243,251}
\newcommand{\hc}{\cellcolor{stereobg}}
\newcommand{\na}{\textcolor{black!32}{--}}
\newcommand{\domood}{\textcolor{black!55}{OOD}}
\newcommand{\domid}{\textcolor{black!85}{In-dom.}}

\renewcommand{\paragraph}[1]{\vspace{.5em}\noindent\textbf{#1}\hspace{0.5em}}

\newcommand{\mtag}[1]{\textsuperscript{\hspace{0.7pt}\tiny\textsf{\textcolor{black!58}{#1}}}}

\definecolor{cvprblue}{rgb}{0.21,0.49,0.74}
\usepackage[pagebackref,breaklinks,colorlinks,allcolors=cvprblue]{hyperref}

\def\combinedpaper{1}
\def\confName{CVPR}
\def\confYear{2027}

\title{StereoHOI: Metric 3D Hand-Object Interaction Recovery \\ from Egocentric Stereo Videos}

\author{Qiwei Wang$^{1}$ \qquad Xiangting Meng$^{1}$ \qquad Xingxing Zuo$^{2,\dagger}$ \qquad Yujiao Shi$^{1,\dagger}$\\[2pt]
{\normalsize $^{1}$ShanghaiTech University \qquad $^{2}$Mohamed bin Zayed University of Artificial Intelligence (MBZUAI)}\\[1pt]
{\tt\small \{wangqw2024, mengxt, shiyj2\}@shanghaitech.edu.cn \quad xingxing.zuo@mbzuai.ac.ae}\\
{\small $^{\dagger}$Corresponding authors.}
}

\begin{document}
\twocolumn[{
  \renewcommand\twocolumn[1][]{#1}%
  \maketitle
  \begin{center}
  \vspace{0.05em}
  \includegraphics[width=\linewidth]{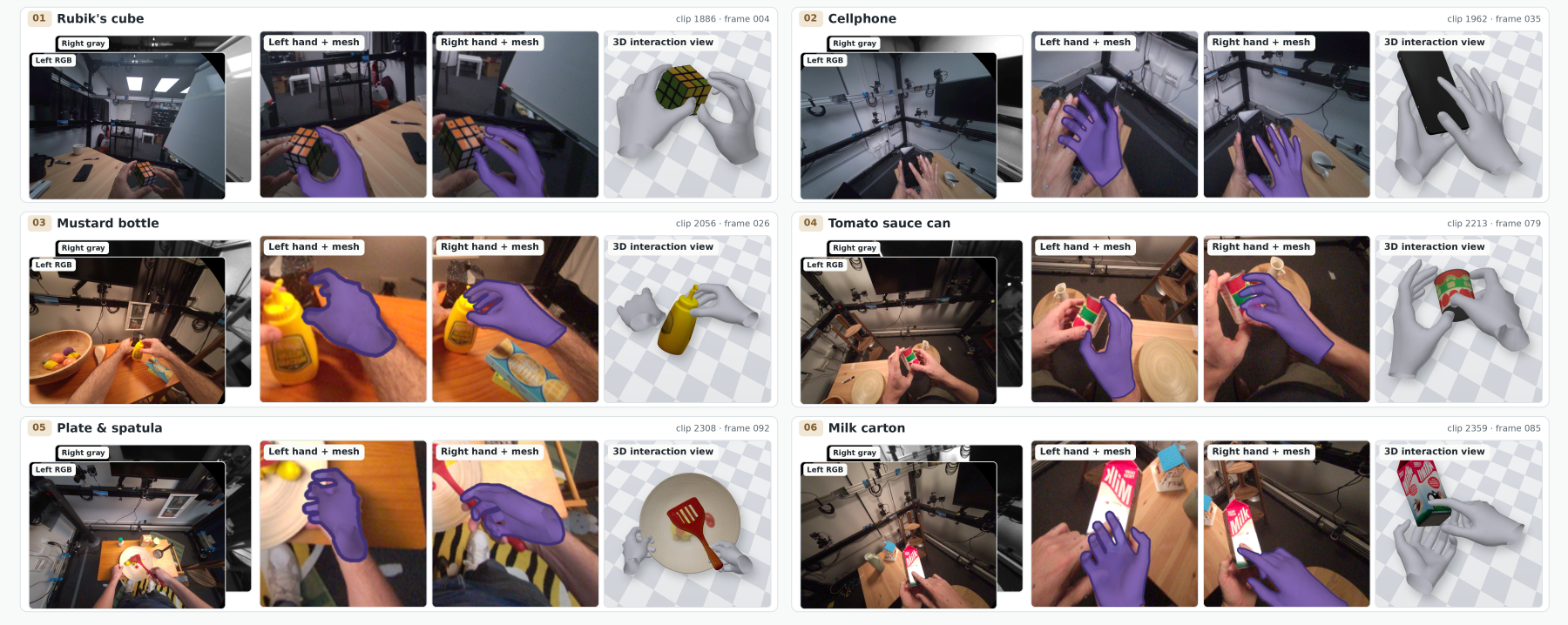}\par
  \vspace{-1.5pt}
  \captionsetup{hypcap=false}
  \captionof{figure}{\textbf{3D Hand-Object Interaction Estimation from Stereo Egocentric Videos.} Given an input HOT3D~\citep{banerjee2024hot3d} video sequence (left), our method tracks and recovers 3D hand meshes and object meshes, enabling metric 3D reconstruction of hand-object interaction in a consistent 3D workspace (right).}
  \captionsetup{hypcap=true}
  \label{fig:teaser}
  \vspace{-0.10em}
\end{center}

}]
\begin{abstract}
Reconstructing 3D hand-object interaction (HOI) in physical metric space is important for skill learning in embodied AI and robotic manipulation.
Existing HOI recovery approaches mostly rely on RGB observations from monocular images or video streams, where the lack of binocular metric scale makes physical hand-object alignment challenging, often necessitating expensive test-time optimization.
While stereo cameras provide binocular disparity cues to resolve metric scale, most existing stereo networks focus primarily on dense surface depth estimation, which cannot directly predict hand keypoints or infer their corresponding metric depths.
In this work, we explore stereo vision for recovering 3D hand-object interaction and present \textbf{StereoHOI}.
Rather than recovering metric hand scale through additional fitting to stereo depth estimates, StereoHOI directly recovers metric hands by fusing monocular hand priors extracted from a frozen hand foundation model within an alternating cross-view attention framework. By encoding the monocular hand priors and camera parameters into conditioned special tokens, StereoHOI implicitly captures binocular disparity cues to predict metric wrist translations and pose residuals. 
Building on these hands, a template-free video pipeline combines binocular SLAM, stereo-scaled object reconstruction, and parallel spatiotemporal hand and 6D object optimization.
This enables placing hands and metric object meshes into a shared metric coordinate frame, simplifying hand-object alignment and supporting video-based interaction recovery. Code will be released; project page: \url{https://eacsai.github.io/StereoHOI-page/}.
\end{abstract}
\vspace{-12pt}

\section{Introduction}
\label{sec:intro}

Wearable cameras on smart glasses and mixed-reality headsets capture human-object interactions directly from an actor's viewpoint~\citep{banerjee2024hot3d}.
Such egocentric observations have recently become a compelling data source for learning dexterous robot skills~\citep{wang2024dexcap,kareer2024egomimic}, offering a scalable complement to teleoperated demonstrations for visuomotor policies~\citep{chi2023diffusionpolicy}.
Translating raw first-person video into actionable 3D priors, however, requires going beyond isolated hand tracking to reconstruct both the articulated hand and the object in a shared, metric 3D workspace.

Recent 3D HOI methods have progressed from template-based tracking with known CAD models~\citep{fan2023arctic} to category-agnostic, template-free reconstruction of unseen objects~\citep{fan2024hold,liu2025easyhoi,chen2026forehoi}.
To handle everyday interactions, modern frameworks~\citep{chen2026forehoi,aytekin2026grasp,paliwal2026do,xu2026choir} commonly adopt a modular strategy, pairing monocular hand estimators~\citep{pavlakos2024reconstructing,potamias2024wilor} with separate object reconstruction pipelines.
However, lacking direct metric scale, separately estimated hand and object meshes suffer from line-of-sight depth errors, leading to interpenetration or hovering.
To resolve this ambiguity, stereo vision offers a natural approach, as stereo cameras are widely deployed on VR headsets (e.g., Quest~3), smart glasses (e.g., Project Aria), and humanoid robots.
While 3D foundation models such as SAM~3D~\citep{sam3dteam2025sam3d3dfyimages} and stereo matching networks~\citep{wen2025stereo} recover object meshes with reasonable metric scale, applying off-the-shelf stereo depth to articulated hands remains difficult.
As noted in robot perception studies~\citep{han2026stereopolicy}, explicit depth maps and point clouds are often noisy and fragile in real-world manipulation.
Moreover, because hands lack distinct texture, stereo depth methods struggle to localize the wrist and joints and often blend hand regions into the background, making subsequent model fitting unreliable and costly.

To address these challenges, we present \textbf{StereoHOI}, a framework for metric 3D hand-object interaction reconstruction from egocentric stereo video.
Rather than relying on noisy stereo depth maps~\citep{han2026stereopolicy}, StereoHOI directly adapts a frozen monocular hand foundation model (HaMeR~\citep{pavlakos2024reconstructing}) to calibrated stereo pairs.
Given left and right views, an alternating cross-view transformer~\citep{wang2025pi3} combines each view's monocular hand priors (joint rotations, hand shape, and 2D wrist location) with camera intrinsics and the stereo baseline to resolve binocular disparity and directly predict metric 3D wrist translation and pose refinements.
Because the predicted hands already carry true metric scale, they align directly with stereo-scaled object meshes (e.g., from SAM~3D~\citep{sam3dteam2025sam3d3dfyimages}) without depth-scale ambiguity.
Over continuous video, we further introduce a multi-frame spatiotemporal optimization algorithm that refines both hand trajectories and 6D object poses in a shared world frame, improving geometric accuracy and temporal stability.

Our main contributions are summarized as follows: (1)~A feed-forward stereo hand network adapting frozen monocular priors. (2)~A template-free stereo video pipeline unifying metric hands and scale-locked objects via binocular SLAM and parallel spatiotemporal optimization. (3)~Evaluations on HOT3D and SHOW3D cutting 3D hand error by $43.2\%$ / $48.6\%$ and raising contact recall to $89.6\%$ / $90.0\%$ over the strongest baselines, while running $7.1\times$--$82.9\times$ faster than prior HOI methods ($14.6$\,min vs.\ $103.3$--$1{,}210$\,min per clip).

\section{Related Work}
\label{sec:related}

\subsection{3D Hand Pose and Mesh Recovery}
\label{sec:related-hand}

Estimating 3D hand pose and mesh has progressed from direct regression~\citep{lin2021end,lin2021mesh} to foundation models~\citep{pavlakos2024reconstructing,potamias2024wilor,moon2023interwild} for parametric recovery~\citep{romero2017embodied}, with recent methods unifying 2D priors with penetration-free diffusion~\citep{han20262dalignment}, modeling 3D sign-language motion~\citep{dong2024signavatar}, or tracking video hands via SLAM~\citep{yu2025dynhamr,potamias2025hawor}, diffusion~\citep{wang2026vidihand,liu2026ace}, flow matching~\citep{zeng2026stablehand,xu2026handflow}, and camera-hand estimation~\citep{liu2026mint,ren2026infinihand}.
However, monocular methods lack binocular cues for metric localization, while headset trackers~\citep{han2022umetrack} omit foundation priors.
In contrast, StereoHOI adapts foundation priors to calibrated stereo pairs to recover metric 3D hands directly.

\subsection{3D Hand-Object Interaction Reconstruction}
\label{sec:related-hoi}

Reconstructing 3D hand-object interaction (HOI) has advanced from template-based tracking with known CAD models~\citep{fan2023arctic,foundationposewen2024} to template-free reconstruction of unseen objects using 2D vision models and contact priors~\citep{liu2025easyhoi,pang2024sparse,pang2025stereo}.
On video, early methods optimize neural implicit fields from scratch~\citep{fan2024hold}, while recent works either pair generative priors with motion or contact optimization taking minutes to hours per clip~\citep{wang2025magichoi,aytekin2026grasp,xu2026choir} or reconstruct 3D objects via sub-minute feed-forward inference~\citep{chen2026forehoi}.
Although monocular pipelines anchor scale via hand priors~\citep{paliwal2026do} or SLAM~\citep{ye2026whole}, single-view inputs still suffer from depth-scale ambiguity, causing penetration or hovering without costly optimization.
In contrast, StereoHOI leverages binocular disparity to ground hands and stereo-derived object meshes (e.g., from SAM~3D~\citep{sam3dteam2025sam3d3dfyimages}) in a shared metric coordinate frame from the outset, enabling direct, scale-consistent interaction.

\section{Method}
\label{sec:method}

\begin{figure*}[t]
  \centering
  \includegraphics[width=\linewidth]{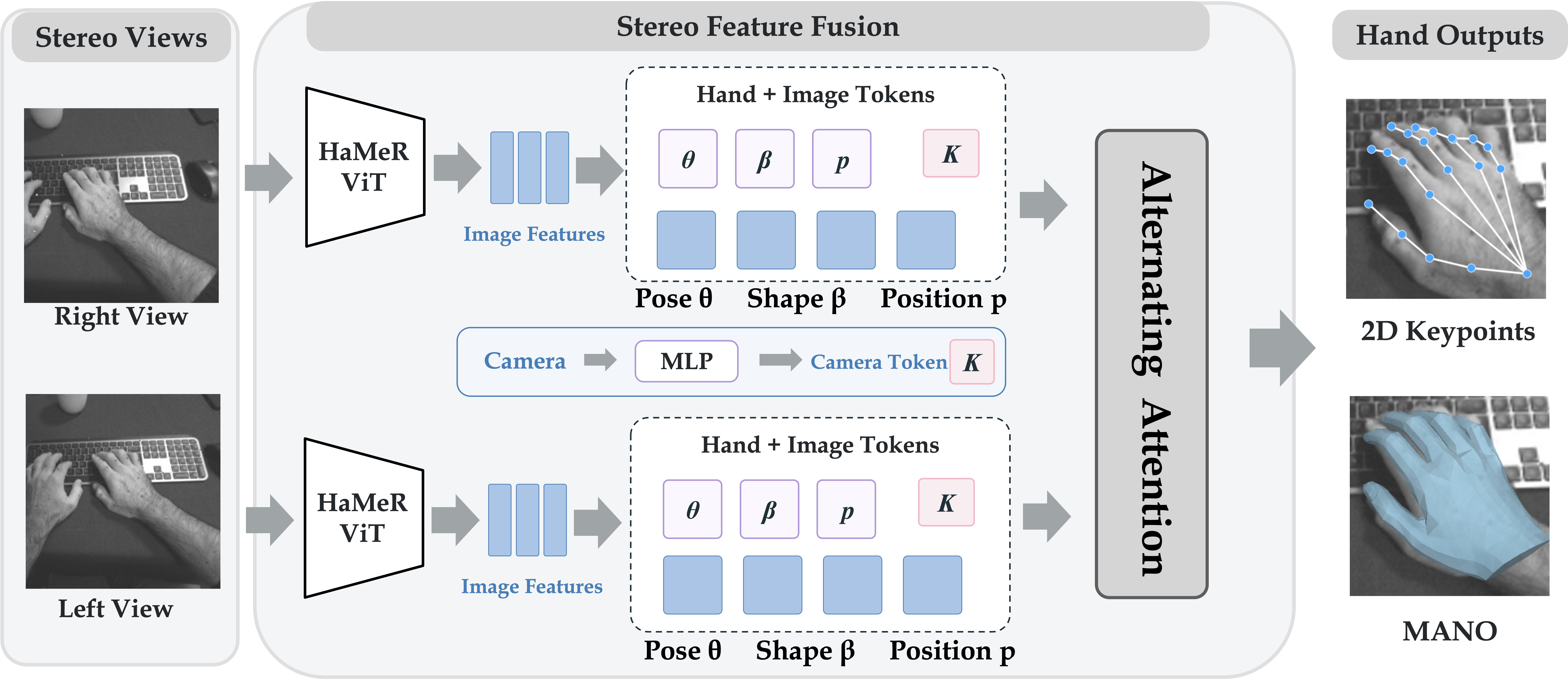}
  \caption{\textbf{Overview of StereoHOI.} Given a stereo image pair, visual patch tokens and initial hand parameters from a frozen monocular HaMeR~\citep{pavlakos2024reconstructing} backbone are concatenated with camera parameters into paired tokens, which are further processed by an alternating cross-view transformer. The updated tokens directly predict 21 2D hand keypoints alongside refined metric MANO parameters---16-joint hand pose $\boldsymbol{\theta}'$, shape $\boldsymbol{\beta}'$, and 3D wrist translation $\mathbf{t}$ (from the position token's refined 2D wrist $\mathbf{p}'$ and depth $z$; \S\ref{sec:method-decoding}). Applied to each frame, this network provides the metric hands for the video pipeline in Figure~\ref{fig:pipeline}.}
  \label{fig:overview}
  \vspace{-0.9em}
\end{figure*}

As illustrated in Figure~\ref{fig:overview}, StereoHOI reconstructs metric 3D hands from a calibrated egocentric stereo pair $(\mathbf{I}_\ell, \mathbf{I}_r)$, with the left view as the reference.
It extracts hand priors from each view with a frozen monocular foundation model and fuses them across views with an alternating cross-view transformer (\S\ref{sec:method-adaptation}).
A dual-branch decoder then predicts 2D hand keypoints directly, in parallel with camera-space MANO parameters and metric translation (\S\ref{sec:method-decoding}), and the whole network is trained end-to-end with multi-task geometry supervision (\S\ref{sec:method-train}).
Building on these frame-wise predictions, we further develop a sequence-level framework for HOI recovery from videos (Figure~\ref{fig:pipeline}), whose spatiotemporal optimization (\S\ref{sec:method-temporal}) refines hand trajectories and 6D object poses in a shared world coordinate frame.

\subsection{Monocular Hand Priors and Cross-View Encoding}
\label{sec:method-adaptation}
\label{sec:method-prior}

\paragraph{Feature extraction and prior decoding.}
Compared with large-scale monocular datasets, existing stereo hand datasets are considerably more limited in size and diversity, making training from scratch prone to poor generalization due to insufficient training data.
Therefore, we adopt a pre-trained monocular HaMeR~\citep{pavlakos2024reconstructing} model as a frozen feature extractor and prior generator.
Following HaMeR, each view is cropped based on hand detections and preprocessed into a normalized strip of $H \times W = 256 \times 192$ pixels, with left hands flipped to right-hand format.
The frozen ViT-H/16 backbone turns each strip into a $16 \times 12$ grid of 192 patch features with 1280 channels, and a linear layer projects them to the hidden dimension $d = 1024$ of our stereo transformer, giving the patch tokens $\mathbf{H}_\ell, \mathbf{H}_r \in \mathbb{R}^{192 \times d}$ of the left and right views.

From the same backbone features, HaMeR's pre-trained heads decode a monocular hand estimate $(\boldsymbol{\theta}_v, \boldsymbol{\beta}_v, \mathbf{p}_v)$ for each view $v \in \{\ell, r\}$, where $\boldsymbol{\theta}_v \in \mathrm{SO}(3)^{16}$ denotes the $16$ MANO joint rotations ($1$ global wrist orientation and $15$ finger joint rotations), $\boldsymbol{\beta}_v \in \mathbb{R}^{10}$ the hand shape, and $\mathbf{p}_v \in \mathbb{R}^2$ the 2D wrist position in the image.
Inspired by the decoupled prediction strategy of WiLoR~\citep{potamias2024wilor}, we use these estimates as hand priors: the left-view estimate is the initial value that our network refines, and the estimates of both views are given to the transformer as tokens.
Unlike WiLoR, which refines its estimate by sampling features along the reprojected mesh, we refine it with binocular disparity cues to recover metric wrist translation.

\paragraph{Prior and camera tokens.}
To reason over visual features and monocular estimates jointly, we project each view's prior into three $d$-dimensional special tokens:
\begin{equation}
\begin{aligned}
  \mathbf{q}_{\theta, v} &= \operatorname{Linear}_\theta(\boldsymbol{\theta}_v), \quad
  \mathbf{q}_{\beta, v} = \operatorname{Linear}_\beta(\boldsymbol{\beta}_v), \\
  \mathbf{q}_{p, v} &= \operatorname{Linear}_p(\mathbf{p}_v), \quad v \in \{\ell, r\}.
\end{aligned}
\end{equation}
Recovering metric depth also requires the cropped strip's stereo geometry $\mathbf{k} = (f_x, f_y, c_x, c_y, b)$---rectified crop intrinsics and baseline $b$---which later drives analytic depth scaling and 3D back-projection (\S\ref{sec:method-decoding}--\S\ref{sec:method-train}).
Because effective focal lengths $f_x$ vary widely across headsets and crop scales, feeding raw $f_x$ into the transformer harms cross-camera generalization.
We instead factor $f_x$ out analytically during decoding (\S\ref{sec:method-decoding}) and encode only the focal-scale-invariant vector $\tilde{\mathbf{k}} = [\log(f_y/|f_x|), (c_x - W/2)/W, (c_y - H/2)/H, \log b]$ (aspect ratio, principal-point offset, and baseline) into a camera token $\mathbf{q}_k = \operatorname{Linear}_{\mathrm{cam}}(\tilde{\mathbf{k}})$.
Prepending $\mathbf{Q}_v = [\mathbf{q}_{\theta, v}, \mathbf{q}_{\beta, v}, \mathbf{q}_{p, v}, \mathbf{q}_k] \in \mathbb{R}^{4 \times d}$ to the patch tokens forms $\mathbf{X}_v = [\mathbf{Q}_v, \mathbf{H}_v] \in \mathbb{R}^{(4 + 192) \times d}$, letting each token gather stereo cues for its target hand parameter.

\paragraph{Alternating cross-view attention.}
The two sequences $\mathbf{X}_\ell$ and $\mathbf{X}_r$ are processed jointly by a randomly initialized 24-layer stereo transformer (inspired by $\pi^3$~\citep{wang2025pi3}), relating both views without explicit cost volumes.
Its layers alternate between two kinds of attention: even layers apply \emph{intra-view self-attention} within each sequence, so that the special tokens gather spatial context from their own view, while odd layers concatenate the two sequences and apply \emph{cross-view joint attention}, so that tokens of one view can attend to the other and find stereo correspondences.
Through this alternation, the right view supplies binocular disparity cues that enrich the left-view tokens.
After the last layer, we take the updated left-view sequence $\mathbf{X}_\ell' = [\mathbf{Q}_\ell', \mathbf{H}_\ell'] \in \mathbb{R}^{(4 + 192) \times d}$, where $\mathbf{Q}_\ell'$ and $\mathbf{H}_\ell'$ are the updated special tokens and patch tokens.
Since the 3D hand is reconstructed in the left (reference) camera frame, only $\mathbf{X}_\ell'$ is used for decoding.

\subsection{Dual-Branch Decoding and Hand Mesh Recovery}
\label{sec:method-decoding}
\label{sec:method-residual}
\label{sec:method-root}

The enriched sequence $\mathbf{X}_\ell' = [\mathbf{Q}_\ell', \mathbf{H}_\ell']$ holds two kinds of tokens, which we decode with two parallel branches: the patch tokens $\mathbf{H}_\ell'$ keep the spatial layout of the image and suit locating 2D keypoints, while the special tokens $\mathbf{Q}_\ell'$ summarize the hand state and suit regressing MANO parameters and the wrist depth.

\paragraph{2D keypoint branch.}
Existing methods such as HaMeR and WiLoR obtain 2D keypoints indirectly by projecting the reconstructed 3D mesh onto the image, so errors in the 3D estimate carry over to the 2D keypoints.
Our 2D keypoint branch instead regresses the 21 keypoint coordinates directly from the patch tokens.
A linear layer first reduces $\mathbf{H}_\ell' \in \mathbb{R}^{192 \times d}$ to 256 channels, and a Gated Attention Unit (GAU)~\citep{hua2022transformer} models the relations among the 192 grid positions, giving $\mathbf{F} = \operatorname{GAU}(\operatorname{Linear}(\mathbf{H}_\ell')) \in \mathbb{R}^{192 \times 256}$.
Global average pooling turns $\mathbf{F}$ into a hand-level descriptor $\bar{\mathbf{f}} = \operatorname{AvgPool}(\mathbf{F}) \in \mathbb{R}^{256}$, from which a linear head predicts the keypoints $\mathbf{U} = \operatorname{Linear}(\bar{\mathbf{f}}) \in \mathbb{R}^{21 \times 2}$ in pixels.

\paragraph{Metric MANO parameter branch.}
This branch recovers the metric 3D hand from the special tokens $\mathbf{Q}_\ell'$.
Three lightweight linear heads decode the pose, shape, and wrist tokens into corrections of the left-view priors and the wrist depth: $\Delta \boldsymbol{\theta} = \operatorname{Linear}_\theta(\mathbf{q}_{\theta, \ell}')$, $\Delta \boldsymbol{\beta} = \operatorname{Linear}_\beta(\mathbf{q}_{\beta, \ell}')$, and $(\Delta \mathbf{p}, \log z) = \operatorname{Linear}_p(\mathbf{q}_{p, \ell}')$, where $\Delta \boldsymbol{\theta}$ holds a residual rotation for each of the 16 joints, projected onto $\mathrm{SO}(3)$ by SVD orthogonalization, $\Delta \boldsymbol{\beta}$ is a shape offset, $\Delta \mathbf{p}$ is a 2D wrist offset bounded to a fraction of the crop size, and $z$ is the metric wrist depth, decoded in log space relative to $|f_x| b / W$ to keep it positive and focal-scale-invariant.
Because the wrist token has gathered disparity cues from the right view through cross-view attention, $z$ recovers the metric depth that a single view cannot provide.
We use these outputs to update the priors: $\boldsymbol{\theta}' = \Delta \boldsymbol{\theta} \cdot \boldsymbol{\theta}_\ell$, $\boldsymbol{\beta}' = \boldsymbol{\beta}_\ell + \Delta \boldsymbol{\beta}$, and $\mathbf{p}' = \mathbf{p}_\ell + \Delta \mathbf{p}$.
We then back-project the refined wrist $\mathbf{p}' = (u', v')$ at depth $z$ into the left camera frame with the camera parameters $\mathbf{k}$, which gives the metric wrist translation
\begin{equation}
  \label{eq:backproj}
  \mathbf{t} \;=\; \Big( \frac{(u' - c_x)\, z}{f_x}, \; \frac{(v' - c_y)\, z}{f_y}, \; z \Big).
\end{equation}
Finally, the differentiable MANO layer maps $(\boldsymbol{\theta}', \boldsymbol{\beta}')$ to the hand mesh $\mathbf{M} \in \mathbb{R}^{778 \times 3}$ and 21 joints $\mathbf{J} \in \mathbb{R}^{21 \times 3}$ (the 16 MANO skeleton joints plus 5 fingertip vertices), which are translated so that the wrist lies at $\mathbf{t}$: $\mathbf{M}, \mathbf{J} = \operatorname{MANO}(\boldsymbol{\theta}', \boldsymbol{\beta}', \mathbf{t})$.
During training, a reprojection term (\S\ref{sec:method-train}) keeps the projected joints $\mathbf{J}$ consistent with the directly predicted keypoints $\mathbf{U}$.

\subsection{Multi-Task Training and Geometry Supervision}
\label{sec:method-train}

\begin{figure*}[t]
  \centering
  \includegraphics[width=\linewidth]{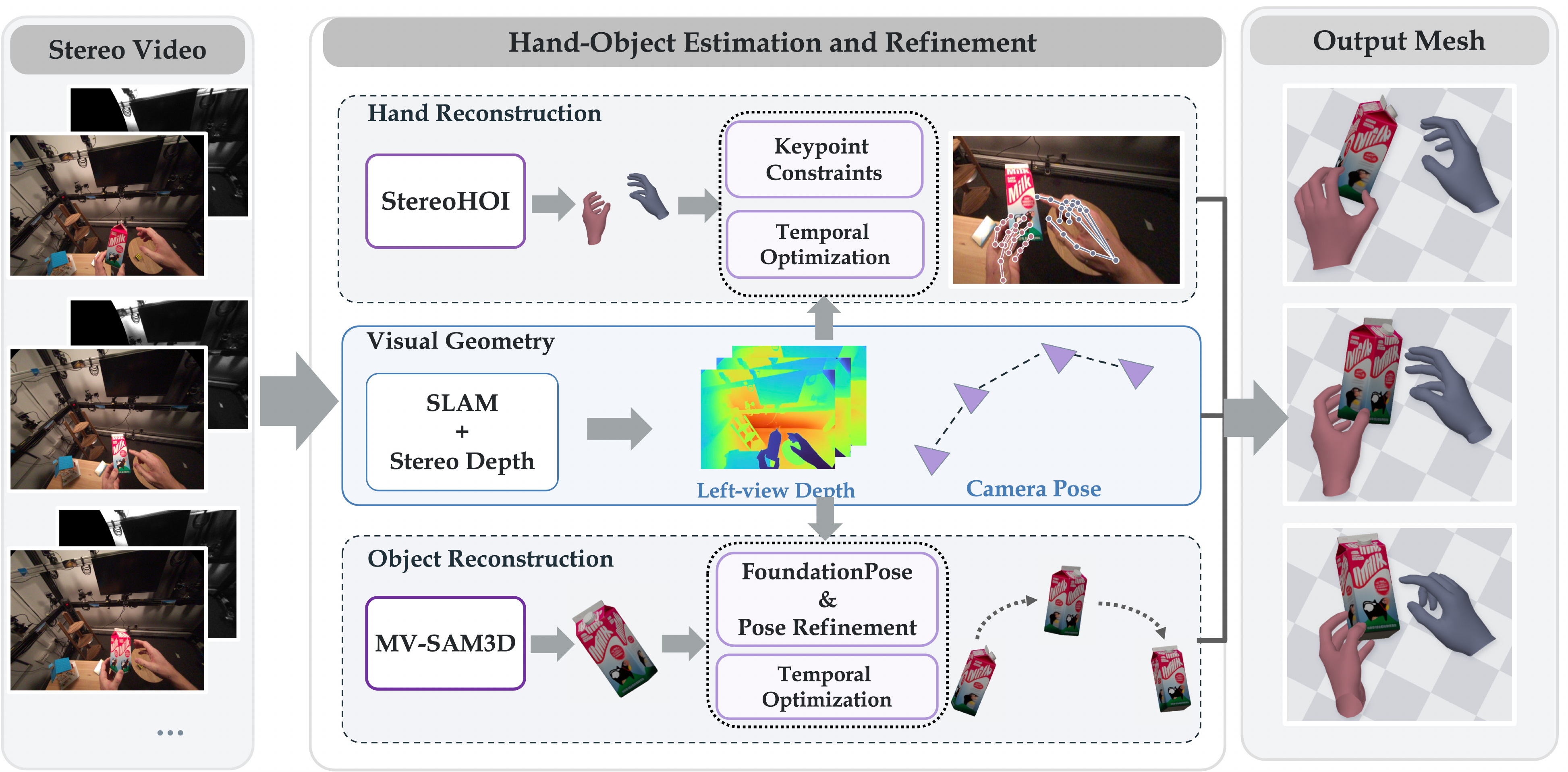}
  \caption{\textbf{System Pipeline for Dynamic 3D Hand-Object Interaction Tracking in Videos.} Given egocentric stereo video frames (left), we run the frame-wise StereoHOI network of Figure~\ref{fig:overview} together with visual SLAM, stereo depth, and 3D object generation (middle), and then optimize hand and object trajectories in parallel, reconstructing metric hand-object interactions in a shared space (right).}
  \label{fig:pipeline}
  \vspace{-0.9em}
\end{figure*}

We train StereoHOI end-to-end.
Each training sample provides annotated MANO parameters $(\boldsymbol{\theta}^*, \boldsymbol{\beta}^*)$, wrist translation $\mathbf{t}^*$ in the left camera frame, and 2D keypoints $\mathbf{U}^*$.
Passing $(\boldsymbol{\theta}^*, \boldsymbol{\beta}^*, \mathbf{t}^*)$ through the MANO layer yields ground-truth 3D joints $\mathbf{J}^* \in \mathbb{R}^{21 \times 3}$ (16 skeleton joints and 5 fingertips in camera space).
To balance image alignment, local articulation, mesh validity, and metric placement, we minimize a multi-task objective with four complementary terms:\par\nopagebreak\vspace{-\baselineskip}%
\begingroup
\setlength{\abovedisplayskip}{3.5pt}%
\setlength{\belowdisplayskip}{3.5pt}%
\setlength{\abovedisplayshortskip}{1.5pt}%
\setlength{\belowdisplayshortskip}{3.5pt}%
\begin{equation}
  \label{eq:loss}
  \mathcal{L} = \lambda_{\mathrm{2D}}\mathcal{L}_{\mathrm{2D}} + \lambda_{\mathrm{3D}}\mathcal{L}_{\mathrm{3D}} + \lambda_{\mathrm{par}}\mathcal{L}_{\mathrm{par}} + \lambda_{\mathrm{met}}\mathcal{L}_{\mathrm{met}}.
\end{equation}%
\endgroup%
\noindent\textbf{2D alignment loss.}
This term supervises the hand in the image plane: $\mathcal{L}_{\mathrm{2D}} = \|\mathbf{U} - \mathbf{U}^*\|_1 + \|\pi(\mathbf{J}, \mathbf{k}) - \mathbf{U}^*\|_1$, computed over valid keypoints.
Here, $\mathbf{U}$ and $\mathbf{J}$ are predicted 2D keypoints and 3D joints, and $\pi(\cdot, \mathbf{k})$ is perspective projection using the intrinsics $(f_x, f_y, c_x, c_y)$ in $\mathbf{k}$.
The first term trains the 2D branch, while the second reprojects $\mathbf{J}$ to ensure 2D--3D geometric consistency.

\noindent\textbf{3D articulation loss.}
While $\mathcal{L}_{\mathrm{2D}}$ enforces image fidelity, this term supervises 3D finger articulation invariant to translation: $\mathcal{L}_{\mathrm{3D}} = \frac{1}{21}\sum_{k=1}^{21} \|(\mathbf{j}_k - \mathbf{t}) - (\mathbf{j}_k^* - \mathbf{t}^*)\|_1$, where $\mathbf{j}_k$ and $\mathbf{j}_k^*$ denote 3D joint positions in $\mathbf{J}$ and $\mathbf{J}^*$.
Subtracting the wrist isolates local finger configuration from camera depth errors.

\noindent\textbf{Parametric MANO loss.}
Joint positions alone cannot uniquely determine MANO parameters.
First, rotating a finger bone along its axis leaves joint centers unchanged, which can cause unnatural mesh twisting.
Second, the shape $\boldsymbol{\beta}$ mainly affects the surface mesh rather than the skeletal joints.
We therefore supervise the pose and shape directly: writing rotation matrices $\boldsymbol{\theta}' = (\mathbf{R}_{\mathrm{global}}, \mathbf{R}_1, \dots, \mathbf{R}_{15})$ for the wrist and 15 finger joints, we use $\mathcal{L}_{\mathrm{par}} = \|\mathbf{R}_{\mathrm{global}} - \mathbf{R}_{\mathrm{global}}^*\|_F^2 + \frac{1}{15}\sum_{j=1}^{15}\|\mathbf{R}_j - \mathbf{R}_j^*\|_F^2 + \|\boldsymbol{\beta}' - \boldsymbol{\beta}^*\|_2^2$, where Frobenius distances provide smooth gradients without angle singularities.

\noindent\textbf{Metric localization loss.}
The previous terms only supervise relative hand pose, and 2D reprojection cannot distinguish a small nearby hand from a large distant one.
We therefore supervise the absolute 3D position directly in meters: $\mathcal{L}_{\mathrm{met}} = \|\mathbf{t} - \mathbf{t}^*\|_2 + \frac{1}{21}\sum_{k=1}^{21} \|\mathbf{j}_k - \mathbf{j}_k^*\|_2$.
This loss encourages the network to use binocular disparity between the two views to resolve metric depth.

\subsection{Temporal Sequence Optimization}
\label{sec:method-temporal}

As illustrated in Figure~\ref{fig:pipeline}, our framework extends frame-wise StereoHOI predictions to continuous video via sequence-level trajectory optimization~\citep{paliwal2026do}.
To decouple motion refinement, binocular DROID-SLAM~\citep{teed2021droid} provides continuous 6-DoF camera poses that place hands and objects in a shared world frame.
Meanwhile, dense metric depth from FoundationStereo~\citep{wen2025stereo} is used solely for object mesh reconstruction and 6D pose tracking.

\paragraph{Hand sequence optimization.} 
\begingroup
\setlength{\abovedisplayskip}{3.5pt}%
\setlength{\belowdisplayskip}{3.5pt}%
\setlength{\abovedisplayshortskip}{1.5pt}%
\setlength{\belowdisplayshortskip}{3.5pt}%
Given per-frame StereoHOI outputs (3D MANO meshes and 2D keypoints), we refine hand trajectories across the video by jointly optimizing temporal motion, 2D projection alignment, and fidelity to network predictions:
\begin{equation}
  \min_{\{\mathbf{x}_t, \boldsymbol{\theta}_t, \boldsymbol{\beta}_t\}} \; \mathcal{L}_{\mathrm{hand}} \;=\; \mathcal{L}_{\mathrm{anchor}} + \lambda_T \mathcal{L}_T + \lambda_{\mathrm{KP}} \mathcal{L}_{\mathrm{KP}}.
\end{equation}%
\endgroup%
\noindent Up to per-term normalization weights (Supplement \S A.1), $\mathcal{L}_{\mathrm{anchor}} = \sum_t (\|\Delta\mathbf{x}_t\|_2^2 + \|\Delta\boldsymbol{\theta}_t\|_2^2 + \|\Delta\boldsymbol{\beta}_t\|_2^2)$ keeps parameter offsets close to the network estimates while fixing wrist rotation (where $\mathbf{x}_t \in \mathbb{R}^3$ denotes the frame-$t$ metric wrist translation), $\mathcal{L}_T = \sum_t (\|\ddot{\mathbf{x}}_t\|_2^2 + \|\ddot{\boldsymbol{\theta}}_t\|_2^2)$ penalizes timestamp-normalized wrist and joint accelerations, and $\mathcal{L}_{\mathrm{KP}} = \sum_{t,k} \rho(\|\pi(\mathbf{j}_{t,k}) - \mathbf{u}_{t,k}\|_2)$ aligns 3D joints $\mathbf{j}_{t,k}$ projected by perspective camera projection $\pi(\cdot)$ with predicted 2D keypoints $\mathbf{u}_{t,k}$ via Charbonnier loss $\rho(s) = \sqrt{1+s^2}-1$.

\begin{table*}[!t]
  \centering
  \scriptsize
  \setlength{\tabcolsep}{1.5pt}
  \setlength{\aboverulesep}{1.3pt}
  \setlength{\belowrulesep}{1.5pt}
  \renewcommand{\arraystretch}{0.91}
  \caption{\textbf{Quantitative comparison on HOT3D and SHOW3D:} \textbf{(a)} single-frame 3D hand reconstruction and video hand tracking (`\na': single-frame-only or video-only); \textbf{(b)} dynamic 3D HOI tracking and predicted-space physical plausibility. \textbf{Bold}: best overall; \underline{underlined}: best OOD (\emph{zero} target-benchmark data). Setup and metric definitions are in \S\ref{sec:exp-setup}.}
  \label{tab:sota_hand}
  \label{tab:sota_video}
  \begin{tabular}{@{}
    >{\centering\arraybackslash}p{10pt}
    >{\raggedright\arraybackslash}p{31.5pt}
    >{\raggedright\arraybackslash}p{\dimexpr\linewidth - 10pt - 31.5pt - 25pt - 4\dimexpr24.5pt\relax - 22.5pt - 29.5pt - 23.5pt - 6pt - 26.5pt - 25.0pt - 29.0pt - 24.0pt - 22.5pt - 28\tabcolsep\relax}
    >{\centering\arraybackslash}p{25pt}
    *{4}{>{\centering\arraybackslash}p{24.5pt}}
    >{\centering\arraybackslash}p{22.5pt}
    >{\centering\arraybackslash}p{29.5pt}
    >{\centering\arraybackslash}p{23.5pt}
    @{}p{6pt}@{}
    >{\centering\arraybackslash}p{26.5pt}
    >{\centering\arraybackslash}p{25.0pt}
    >{\centering\arraybackslash}p{29.0pt}
    >{\centering\arraybackslash}p{24.0pt}
    >{\centering\arraybackslash}p{22.5pt}
  @{}}
    \toprule
    \multicolumn{4}{@{}l}{\textbf{(a) 3D Hand \& Video Tracking}} & \multicolumn{7}{c}{\textbf{Single-Frame Hand}} & & \multicolumn{5}{c@{}}{\textbf{Video Hand Tracking}} \\
    \cmidrule(r){1-4} \cmidrule(lr){5-11} \cmidrule(l){13-17}
    & \textcolor{black!70}{Input} & \textcolor{black!70}{Method} & \textcolor{black!70}{Dom.} & CS-J\,$\downarrow$ & CS-V\,$\downarrow$ & R-J\,$\downarrow$ & PA-J\,$\downarrow$ & CT\,$\downarrow$ & GO ($^\circ$)\,$\downarrow$ & EPE\,$\downarrow$ & & MPJPE\,$\downarrow$ & W-MP\,$\downarrow$ & WA-MP\,$\downarrow$ & Jitter\,$\downarrow$ & RTE\,$\downarrow$ \\
    \midrule
    \multirow{13}{*}{\rotatebox[origin=c]{90}{\textbf{HOT3D}}} & \multirow{7}{*}{Monocular} & WiLoR & \domid & 53.47 & 53.17 & 20.84 & 6.48 & 47.25 & 13.13 & 16.32 &  & \na & \na & \na & \na & \na \\
     &  & Hamba & \domood & 68.24 & 67.15 & 58.55 & 8.94 & 45.60 & 37.51 & 11.28 &  & \na & \na & \na & \na & \na \\
     &  & HaWoR\mtag{V,K,S} & \domid & 33.82 & 34.21 & 14.28 & 5.28 & 39.65 & 8.77 & 7.34 &  & 36.27 & 42.47 & 14.62 & 7.31 & 4.05 \\
     &  & Dyn-HaMR\mtag{V,K,S} & \domood & 90.64 & 90.83 & 30.40 & 10.06 & 91.55 & 20.12 & 7.34 &  & 58.98 & 61.30 & 28.95 & 6.34 & 5.53 \\
     &  & StableHand\mtag{V,K,S} & \domid & \na & \na & \na & \na & \na & \na & \na &  & 39.00 & 38.72 & 17.17 & \textbf{2.47} & 3.57 \\
     &  & HaMeR & \domood & 65.49 & 64.77 & 59.32 & 9.17 & 48.99 & 37.59 & 10.86 &  & 73.04 & 92.36 & 29.30 & 13.43 & 6.45 \\
     &  & HaMeR-FT (w/ $K$)\mtag{K} & \domid & 22.96 & 22.87 & 11.41 & 5.35 & 21.19 & 7.16 & 3.45 &  & 23.62 & 34.82 & 16.14 & 10.21 & 3.38 \\
    \arrayrulecolor{black!28}\cmidrule{2-17}\arrayrulecolor{black}
     & \multirow{6}{*}{Stereo} & UmeTrack\mtag{V,K} & \domood & 50.61 & \na & 25.91 & 10.95 & 44.63 & 14.92 & 12.29 &  & \underline{30.60} & 106.32 & \underline{19.85} & \underline{5.02} & \underline{2.38} \\
     &  & HaMeR-FT (tri.)\mtag{K} & \domid & 19.94 & 19.90 & 11.41 & 5.35 & 18.89 & 7.16 & 3.21 &  & 19.75 & 33.74 & 14.97 & 11.45 & 3.20 \\
     &  & POEM-v2-FT\mtag{K} & \domood & 2205.53 & 2205.66 & 37.30 & 13.75 & 2206.44 & \na & 9.77 &  & 1588.23 & 424.75 & 69.71 & 5082.19 & 844.82 \\
     &  & POEM-v2-FT\mtag{K} & \domid & 14.55 & 14.56 & 13.82 & 6.57 & 12.71 & \na & 3.45 &  & 13.14 & 30.69 & 11.91 & 8.71 & 2.78 \\
     &  & \hc \textbf{StereoHOI\mtag{K}} & \hc \domood & \hc \underline{37.31} & \hc \underline{37.24} & \hc \underline{20.01} & \hc \underline{7.49} & \hc \underline{35.01} & \hc \underline{11.13} & \hc \underline{4.84} & \hc & \hc 38.08 & \hc \underline{48.52} & \hc 19.88 & \hc 11.32 & \hc 3.99 \\
     &  & \hc \textbf{StereoHOI\mtag{K}} & \hc \domid & \hc \textbf{8.26} & \hc \textbf{8.16} & \hc \textbf{6.40} & \hc \textbf{3.44} & \hc \textbf{6.94} & \hc \textbf{3.97} & \hc \textbf{1.84} & \hc & \hc \textbf{8.01} & \hc \textbf{13.29} & \hc \textbf{7.47} & \hc 5.78 & \hc \textbf{1.67} \\
    \midrule
    \multirow{13}{*}{\rotatebox[origin=c]{90}{\textbf{SHOW3D}}} & \multirow{7}{*}{Monocular} & WiLoR & \domood & 39.89 & 39.63 & 29.84 & 7.06 & 36.64 & 20.97 & 12.23 &  & \na & \na & \na & \na & \na \\
     &  & Hamba & \domood & 43.41 & 43.15 & 33.67 & 7.68 & 39.81 & 23.86 & 12.13 &  & \na & \na & \na & \na & \na \\
     &  & HaWoR\mtag{V,K,S} & \domood & 32.13 & 32.16 & 16.61 & \underline{6.88} & 30.10 & 9.21 & 7.09 &  & 17.71 & 26.18 & 15.69 & 11.34 & 3.36 \\
     &  & Dyn-HaMR\mtag{V,K,S} & \domood & 40.00 & 40.45 & 20.33 & 9.40 & 38.15 & 11.93 & \underline{5.57} &  & 23.15 & 31.42 & 16.90 & 8.51 & 2.43 \\
     &  & StableHand\mtag{V,K,S} & \domood & \na & \na & \na & \na & \na & \na & \na &  & 26.64 & 34.74 & 16.19 & \textbf{\underline{2.54}} & 2.16 \\
     &  & HaMeR & \domood & 43.10 & 42.69 & 31.88 & 7.70 & 39.73 & 22.83 & 12.30 &  & 27.30 & 39.48 & 18.11 & 9.69 & 2.49 \\
     &  & HaMeR-FT (w/ $K$)\mtag{K} & \domid & 17.15 & 17.03 & 9.82 & 5.37 & 15.32 & 6.28 & 4.64 &  & 9.34 & 16.56 & 9.98 & 7.78 & 1.58 \\
    \arrayrulecolor{black!28}\cmidrule{2-17}\arrayrulecolor{black}
     & \multirow{6}{*}{Stereo} & UmeTrack\mtag{V,K} & \domood & 38.19 & \na & 31.92 & 9.73 & 35.97 & \na & 7.88 &  & 36.22 & 49.93 & 16.06 & 6.52 & 2.24 \\
     &  & HaMeR-FT (tri.)\mtag{K} & \domid & 14.29 & 14.20 & 9.82 & 5.37 & 12.21 & 6.28 & 4.34 &  & 9.34 & 15.50 & 9.26 & 7.35 & 1.49 \\
     &  & POEM-v2-FT\mtag{K} & \domood & 51.16 & 50.33 & 25.88 & 10.74 & 48.07 & \na & 9.45 &  & 21.73 & 29.03 & 17.37 & 13.83 & 2.70 \\
     &  & POEM-v2-FT\mtag{K} & \domid & 14.96 & 14.94 & 13.64 & 7.22 & 11.29 & \na & 5.51 &  & 12.40 & 17.48 & 10.52 & 8.09 & 1.46 \\
     &  & \hc \textbf{StereoHOI\mtag{K}} & \hc \domood & \hc \underline{20.17} & \hc \underline{20.00} & \hc \underline{14.89} & \hc 7.06 & \hc \underline{17.52} & \hc \underline{8.40} & \hc 6.09 & \hc & \hc \underline{13.49} & \hc \underline{18.14} & \hc \underline{10.52} & \hc 6.76 & \hc \underline{1.48} \\
     &  & \hc \textbf{StereoHOI\mtag{K}} & \hc \domid & \hc \textbf{7.35} & \hc \textbf{7.27} & \hc \textbf{5.94} & \hc \textbf{3.72} & \hc \textbf{5.86} & \hc \textbf{4.03} & \hc \textbf{3.15} & \hc & \hc \textbf{6.32} & \hc \textbf{10.49} & \hc \textbf{6.21} & \hc 5.00 & \hc \textbf{0.86} \\
    \bottomrule
  \end{tabular}

  \vspace{1.5mm}

  \begin{tabular}{@{}
    >{\centering\arraybackslash}p{10pt}
    >{\raggedright\arraybackslash}p{31.5pt}
    >{\raggedright\arraybackslash}p{\dimexpr\linewidth - 10pt - 31.5pt - 25pt - 26.5pt - 25.0pt - 22.5pt - 4\dimexpr23.5pt\relax - 10pt - 3\dimexpr24.5pt\relax - 23.5pt - 23.0pt - 26\tabcolsep\relax}
    >{\centering\arraybackslash}p{25pt}
    >{\centering\arraybackslash}p{26.5pt}
    >{\centering\arraybackslash}p{25.0pt}
    >{\centering\arraybackslash}p{22.5pt}
    @{}p{5pt}@{}
    *{4}{>{\centering\arraybackslash}p{23.5pt}}
    @{}p{5pt}@{}
    *{3}{>{\centering\arraybackslash}p{24.5pt}}
    >{\centering\arraybackslash}p{23.5pt}
    >{\centering\arraybackslash}p{23.0pt}
  @{}}
    \toprule
    \multicolumn{4}{@{}l}{\textbf{(b) Dynamic 3D HOI}} & \multicolumn{3}{c}{\textbf{Hand Motion}} & & \multicolumn{4}{c}{\textbf{3D Object}} & & \multicolumn{5}{c@{}}{\textbf{Physics \& Contact (Pred.\ Space)}} \\
    \cmidrule(r){1-4} \cmidrule(lr){5-7} \cmidrule(lr){9-12} \cmidrule(l){14-18}
    & \textcolor{black!70}{Input} & \textcolor{black!70}{Method} & \textcolor{black!70}{Dom.} & MPJPE\,$\downarrow$ & W-MP\,$\downarrow$ & RTE\,$\downarrow$ & & CD\,$\downarrow$ & F-10\,$\uparrow$ & $\text{CD}_h$\,$\downarrow$ & ATE\,$\downarrow$ & & Pen-D\,$\downarrow$ & Pen-V\,$\downarrow$ & C-Rec\,$\uparrow$ & C-F1\,$\uparrow$ & Slip\,$\downarrow$ \\
    \midrule
    \multirow{8}{*}{\rotatebox[origin=c]{90}{\textbf{HOT3D}}} & \multirow{4}{*}{Monocular} & HOLD\mtag{V,K,S} & \domood & 152.63 & 100.81 & 37.83 &  & 22.41 & 0.16 & 11.90 & 0.339 &  & 9.12 & 3.00 & 1.4 & 22.2 & 37.46 \\
     &  & BIGS\mtag{V,K,S} & \domood & 143.25 & 124.12 & 39.09 &  & 22.76 & 0.14 & 13.45 & 0.344 &  & 9.19 & 3.99 & 0.7 & 19.2 & 42.64 \\
     &  & MagicHOI\mtag{V,K,S} & \domood & 70.69 & 50.86 & 17.86 &  & 5.67 & 0.20 & 4.95 & 0.041 &  & 8.52 & 2.94 & 30.3 & \underline{46.7} & \underline{4.47} \\
     &  & Do as I Do\mtag{V,K,S} & \domid & 22.18 & 31.77 & 2.23 &  & 4.26 & 0.30 & 3.14 & 0.038 &  & 4.95 & 1.56 & 53.2 & 36.0 & 12.53 \\
    \arrayrulecolor{black!28}\cmidrule{2-18}\arrayrulecolor{black}
     & \multirow{4}{*}{Stereo} & Do as I Do (Stereo)\mtag{V,K,S} & \domid & 75.07 & 77.03 & 9.12 &  & 2.19 & 0.52 & 7.14 & 0.056 &  & \textbf{1.22} & \textbf{0.34} & 54.6 & 32.0 & 29.91 \\
     &  & HaMeR-FT (tri.) + FP\mtag{V,K,S} & \domid & 19.75 & 33.74 & 3.20 &  & 1.71 & 0.70 & 2.39 & 0.033 &  & 1.98 & 0.70 & 82.5 & 58.2 & 9.88 \\
     &  & \hc \textbf{StereoHOI\mtag{V,K,S}} & \hc \domood & \hc \underline{37.99} & \hc \underline{48.33} & \hc \underline{3.91} & \hc & \hc \textbf{\underline{0.76}} & \hc \textbf{\underline{0.79}} & \hc \underline{3.19} & \hc \textbf{\underline{0.015}} & \hc & \hc \underline{1.70} & \hc \underline{0.52} & \hc \underline{70.4} & \hc 46.0 & \hc 6.03 \\
     &  & \hc \textbf{StereoHOI\mtag{V,K,S}} & \hc \domid & \hc \textbf{8.02} & \hc \textbf{13.46} & \hc \textbf{1.62} & \hc & \hc \textbf{0.76} & \hc \textbf{0.79} & \hc \textbf{0.99} & \hc \textbf{0.015} & \hc & \hc 1.97 & \hc 0.63 & \hc \textbf{89.6} & \hc \textbf{66.9} & \hc \textbf{3.58} \\
    \midrule
    \multirow{8}{*}{\rotatebox[origin=c]{90}{\textbf{SHOW3D}}} & \multirow{4}{*}{Monocular} & HOLD\mtag{V,K,S} & \domood & 27.13 & 50.92 & 4.02 &  & 37.75 & 0.24 & 3.75 & \textbf{\underline{0.008}} &  & 15.87 & 11.25 & 33.7 & 39.8 & \textbf{\underline{5.20}} \\
     &  & BIGS\mtag{V,K,S} & \domood & 27.13 & 55.43 & 4.34 &  & 38.06 & 0.26 & 3.85 & \textbf{\underline{0.008}} &  & 14.72 & 11.28 & 36.3 & 43.2 & 5.37 \\
     &  & MagicHOI\mtag{V,K,S} & \domood & 27.11 & 47.06 & 4.17 &  & 93.36 & 0.16 & 4.43 & 0.010 &  & 9.07 & 7.84 & 57.9 & 38.3 & 6.37 \\
     &  & Do as I Do\mtag{V,K,S} & \domood & 17.71 & 26.18 & 3.36 &  & 30.30 & 0.33 & 3.04 & 0.012 &  & 5.83 & 2.79 & 37.7 & 34.2 & 9.56 \\
    \arrayrulecolor{black!28}\cmidrule{2-18}\arrayrulecolor{black}
     & \multirow{4}{*}{Stereo} & Do as I Do (Stereo)\mtag{V,K,S} & \domid & 8.52 & 39.36 & 6.10 &  & 571.74 & 0.29 & 6.13 & 0.023 &  & 4.04 & 2.07 & 30.1 & 21.3 & 47.16 \\
     &  & HaMeR-FT (tri.) + FP\mtag{V,K,S} & \domid & 9.34 & 15.50 & 1.49 &  & 339.29 & \textbf{0.62} & 4.74 & 0.015 &  & \textbf{2.75} & 1.90 & 79.4 & \textbf{56.8} & 11.07 \\
     &  & \hc \textbf{StereoHOI\mtag{V,K,S}} & \hc \domood & \hc \underline{13.41} & \hc \underline{17.68} & \hc \underline{1.42} & \hc & \hc \underline{8.83} & \hc \underline{0.45} & \hc \underline{2.15} & \hc 0.009 & \hc & \hc \underline{3.03} & \hc \textbf{\underline{1.79}} & \hc \underline{82.9} & \hc \underline{43.6} & \hc 6.29 \\
     &  & \hc \textbf{StereoHOI\mtag{V,K,S}} & \hc \domid & \hc \textbf{6.29} & \hc \textbf{10.17} & \hc \textbf{0.83} & \hc & \hc \textbf{8.31} & \hc 0.44 & \hc \textbf{1.62} & \hc \textbf{0.008} & \hc & \hc 3.16 & \hc 1.83 & \hc \textbf{90.0} & \hc 47.1 & \hc \textbf{5.20} \\
    \bottomrule
  \end{tabular}
  \vspace{1.0mm}

  \noindent{\scriptsize \textbf{Input Tags:}\quad \textbf{\textsf{\textcolor{black!62}{V}}}\,=\,Video-based \quad$\cdot$\quad \textbf{\textsf{\textcolor{black!62}{K}}}\,=\,Camera intrinsics $K$ \quad$\cdot$\quad \textbf{\textsf{\textcolor{black!62}{S}}}\,=\,SLAM / SfM \quad$\cdot$\quad No tag\,=\,Single-frame RGB w/o $K$ or SLAM}\par
  \vspace{-0.9em}
\end{table*}

\paragraph{Object reconstruction and tracking.}
For manipulated objects without CAD models, we decouple category-agnostic 3D geometry acquisition from dynamic 6D tracking.
Given multi-view keyframes with SAM~3.1~\citep{carion2025sam3} masks and FoundationStereo~\citep{wen2025stereo} depth, MV-SAM3D~\citep{li2026mvsam3d} generates a canonical 3D mesh template whose metric scale is aligned with stereo depth and locked once across the sequence, preventing temporal scale breathing.
FoundationPose~\citep{foundationposewen2024} initializes candidate 6D poses across frames; mapping them into static world coordinates via DROID-SLAM~\citep{teed2021droid} resolves head-rotation ambiguities and orientation flips under occlusion.
The 6D trajectory $\{\mathbf{T}_t = (\mathbf{R}_t, \mathbf{t}_t)\}$ is refined by minimizing:
\begin{equation}
  \mathcal{L}_{\mathrm{obj}} = \mathcal{L}_{\mathrm{align}} + \lambda_{\mathrm{anchor}}\mathcal{L}_{\mathrm{anchor}} + \lambda_{\mathrm{smooth}}\mathcal{L}_{\mathrm{smooth}}.
\end{equation}
\noindent\textbf{Flow--depth alignment ($\mathcal{L}_{\mathrm{align}}$).}
To align consecutive poses with image motion and metric stereo depth, we track visible object corners between frames $t$ and $t+1$ via bidirectional pyramidal Lucas--Kanade optical flow~\citep{lucas1981iterative} (keeping matches with forward--backward error $< 1$\,px).
Using stereo depth, each matched pixel pair $(\mathbf{u}_t^i, \mathbf{u}_{t+1}^i)$ is lifted into camera-frame 3D points $(\mathbf{P}_t^i, \mathbf{P}_{t+1}^i)$.
Since the object is rigid, applying the relative inter-frame motion $\mathbf{T}_{t\to t+1} = \mathbf{T}_{t+1}\mathbf{T}_t^{-1}$ predicts where $\mathbf{P}_t^i$ should land at frame $t+1$: $\hat{\mathbf{P}}_{t+1}^i = \mathbf{T}_{t\to t+1}\mathbf{P}_t^i$.
We then compare $\hat{\mathbf{P}}_{t+1}^i$ against both $\mathbf{u}_{t+1}^i$ and $\mathbf{P}_{t+1}^i$ with the Charbonnier loss $\rho(\cdot)$:
$\mathcal{L}_{\mathrm{align}} = \sum_{t,i}(\rho(\|\pi(\hat{\mathbf{P}}_{t+1}^i) - \mathbf{u}_{t+1}^i\|_2) + \rho(\|\hat{\mathbf{P}}_{t+1}^i - \mathbf{P}_{t+1}^i\|_2))$,
where 2D reprojection through $\pi(\cdot)$ guides in-plane motion and 3D distance anchors depth along the viewing ray.

\noindent\textbf{Trust-region anchor ($\mathcal{L}_{\mathrm{anchor}}$).}
When the hand heavily occludes the object, few flow tracks remain visible and alignment alone can drift.
We therefore pull each pose toward its initial FoundationPose estimate $(\mathbf{R}_t^{(0)}, \mathbf{t}_t^{(0)})$ via $\mathcal{L}_{\mathrm{anchor}} = \sum_t(\|\mathbf{t}_t - \mathbf{t}_t^{(0)}\|_2^2 + \|\operatorname{Log}(\mathbf{R}_t^{(0)\top}\mathbf{R}_t)\|_2^2)$, where $\operatorname{Log}(\mathbf{R}_t^{(0)\top}\mathbf{R}_t) \in \mathbb{R}^3$ measures the axis-angle rotation difference on $\mathrm{SO}(3)$.

\noindent\textbf{World-frame smoothness ($\mathcal{L}_{\mathrm{smooth}}$).}
Finally, because camera-frame poses mix object motion with head movement, we map each pose into the static DROID-SLAM world frame $(\mathbf{R}_t^w, \mathbf{t}_t^w)$ and penalize sudden motion jumps via $\mathcal{L}_{\mathrm{smooth}} = \sum_t(\rho(\|\ddot{\mathbf{t}}_t^w\|_2) + \rho(\|\Delta\mathbf{R}_{t+1}^w - \Delta\mathbf{R}_t^w\|_F))$, where $\ddot{\mathbf{t}}_t^w = \mathbf{t}_{t+1}^w - 2\mathbf{t}_t^w + \mathbf{t}_{t-1}^w$ is the discrete translation acceleration and $\Delta\mathbf{R}_t^w = \mathbf{R}_t^w(\mathbf{R}_{t-1}^w)^\top$ is the step-to-step rotation change (see Supplement~\S A.2 for per-term weights and visibility gating).

Optimizing hands and objects independently in the shared metric space yields accurate 3D alignment, substantially reducing hovering and interpenetration.

\begin{figure*}[t]
  \centering
  \includegraphics[width=\linewidth]{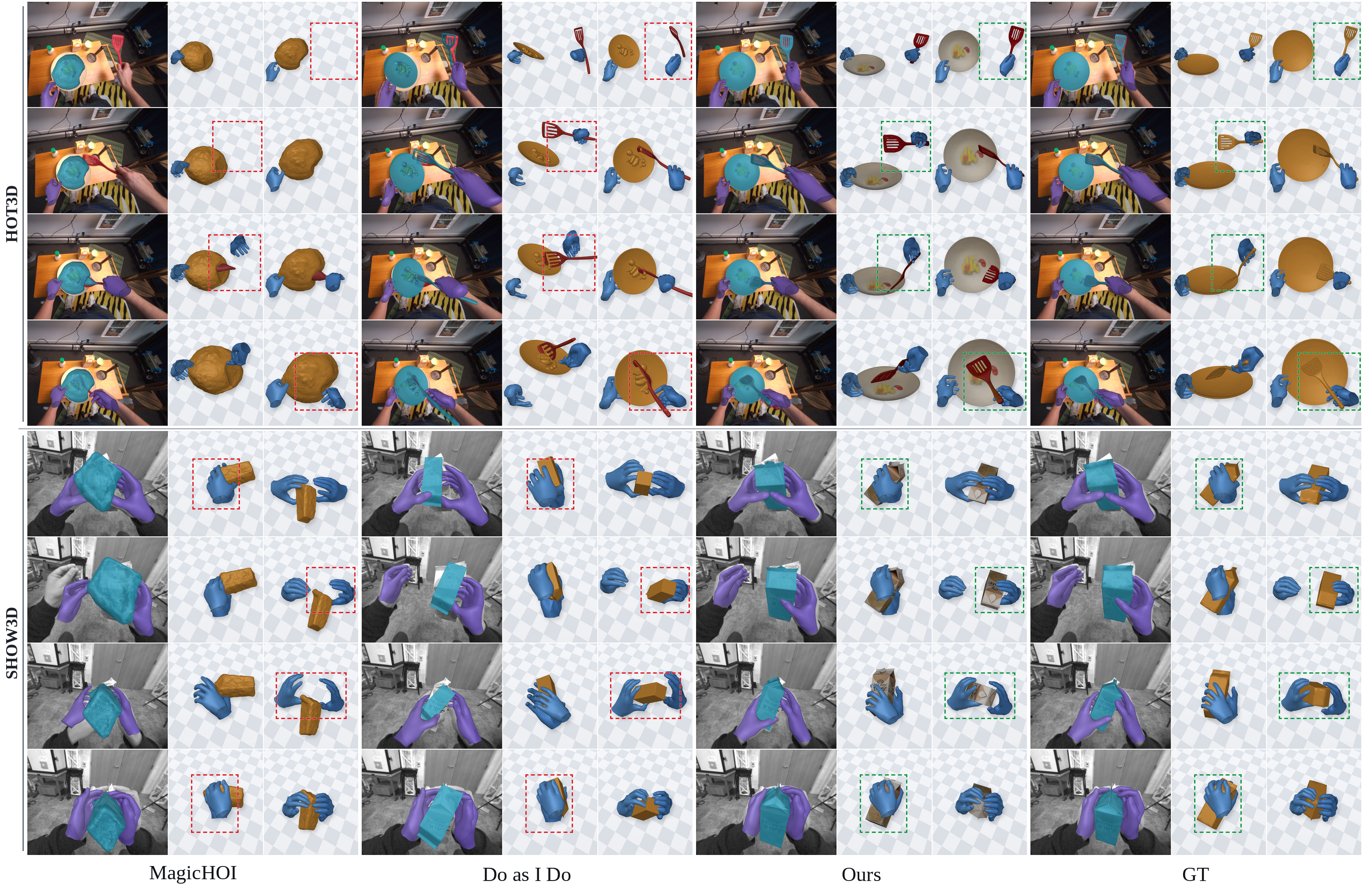}
  \caption{\textbf{Qualitative comparison of dynamic 3D hand-object interaction reconstruction} across representative egocentric video sequences on the HOT3D (top) and SHOW3D (bottom) benchmarks. For each sequence, we compare our reconstructed 3D hands and metric objects against state-of-the-art methods MagicHOI~\citep{wang2025magichoi} and Do as I Do~\citep{paliwal2026do}, alongside the Ground Truth (GT).}
  \label{fig:qualitative}
  \par\vspace{-0.6em}
\end{figure*}

\begin{table*}[t]
  \centering
  \scriptsize
  \setlength{\aboverulesep}{1.1pt}
  \setlength{\belowrulesep}{1.3pt}
  \caption{\textbf{Ablation studies and efficiency comparisons} (all single-frame variants trained solely on HOT3D for $6$ epochs; errors in mm unless noted): \textbf{(a)} single-frame architecture and component ablations on HOT3D Aria (native MANO 21-joint protocol; $^\dagger$lifts monocular HaMeR with FoundationStereo depth; $^\ddagger$Table~\ref{tab:sota_hand}a 21-joint mesh regressor, vs.\ $10.05 / 7.56 / 4.06 / 8.21\,\mathrm{mm}$ for Ours); \textbf{(b)} hand sequence trajectory optimization; \textbf{(c)} object sequence tracking optimization; \textbf{(d)} runtime and peak GPU memory (MiB) on a 150-frame clip.}
  \label{tab:ablation}
  \begin{minipage}[t]{0.49\linewidth}
    \vspace{0pt}
    \centering
    \renewcommand{\arraystretch}{0.94}
    \setlength{\tabcolsep}{2pt}
    \begin{tabular}{@{}
      >{\raggedright\arraybackslash}p{\dimexpr\linewidth - 26pt - 3\dimexpr24pt\relax - 8\tabcolsep\relax}
      >{\centering\arraybackslash}p{26pt}
      *{3}{>{\centering\arraybackslash}p{24pt}}
    @{}}
      \toprule
      \multicolumn{5}{@{}l}{\textbf{(a) Single-Frame Stereo Architecture \& Component Ablations}} \\
      \midrule
      Configuration & CS-J\,$\downarrow$ & R-J\,$\downarrow$ & PA-J\,$\downarrow$ & CT\,$\downarrow$ \\
      \midrule
      \hc \textbf{StereoHOI (Ours, 24L)} & \hc \textbf{10.77} & \hc \textbf{8.73} & \hc 4.95 & \hc \textbf{8.21} \\
      \midrule
      \multicolumn{5}{@{}l}{\textit{Stereo Fusion Design}} \\
      HaMeR + Stereo Depth Lift$^\dagger$ & 108.33 & 11.51 & 5.72 & 108.70 \\
      Shallow Late Concatenation & 12.09 & 9.15 & 5.06 & 9.60 \\
      Epipolar Cost Volume & 11.85 & 8.98 & 4.98 & 9.38 \\
      Grid-Aligned Token MLP & 11.42 & 8.93 & 4.98 & 8.89 \\
      Full Joint Self-Attention & 11.24 & 8.83 & \textbf{4.92} & 8.60 \\
      \midrule
      \multicolumn{5}{@{}l}{\textit{Stereo Input \& Camera Geometry}} \\
      w/o Right View (Monocular) & 14.13 & 9.95 & 5.34 & 11.66 \\
      w/o Disparity (Duplicated Left) & 13.76 & 9.83 & 5.23 & 11.30 \\
      w/o Camera Token ($\mathbf{q}_k\!=\!\mathbf{0}$)$^\ddagger$ & 14.91 & 8.20 & 4.10 & 12.62 \\
      \midrule
      \multicolumn{5}{@{}l}{\textit{Monocular Priors \& Decoding}} \\
      w/o Prior Tokens & 11.88 & 9.30 & 5.15 & 9.29 \\
      w/o Residual Decoding & 11.45 & 9.24 & 5.10 & 8.89 \\
      \midrule
      \multicolumn{5}{@{}l}{\textit{Stereo Transformer Depth}} \\
      18 Layers (9+9 Alt.) & 11.58 & 9.27 & 5.08 & 8.98 \\
      36 Layers (18+18 Alt.) & 11.27 & 9.14 & 5.00 & 8.65 \\
      \bottomrule
    \end{tabular}
  \end{minipage}\hfill
  \begin{minipage}[t]{0.49\linewidth}
    \vspace{0pt}
    \centering
    \setlength{\aboverulesep}{1.8pt}
    \setlength{\belowrulesep}{2.0pt}
    \renewcommand{\arraystretch}{1.143}
    \begin{tabular}{@{}l@{}}
      \toprule
      \setlength{\tabcolsep}{1.5pt}%
      \begin{tabular}{@{}
        >{\raggedright\arraybackslash}p{\dimexpr\linewidth - 134pt - 8\tabcolsep\relax}
        >{\centering\arraybackslash}p{33pt}
        >{\centering\arraybackslash}p{34pt}
        >{\centering\arraybackslash}p{32pt}
        >{\centering\arraybackslash}p{35pt}
      @{}}
        \multicolumn{5}{@{}l}{\textbf{(b) Hand Sequence Refinement Ablation}} \\
        \midrule[0.04em]
        Method & MPJPE\,$\downarrow$ & WA-MP\,$\downarrow$ & Jitter\,$\downarrow$ & RTE (\%)\,$\downarrow$ \\
        \midrule[0.04em]
        \hc \textbf{Full Model} & \hc \textbf{10.302} & \hc \textbf{9.588} & \hc \textbf{5.207} & \hc \textbf{2.017} \\
        w/o $\mathcal{L}_{\mathrm{KP}}$ & 10.819 & 10.056 & 5.214 & \textbf{2.017} \\
        w/o $\mathcal{L}_T$ & 10.511 & 9.821 & 7.495 & 2.089
      \end{tabular} \\
      \midrule[0.075em]
      \setlength{\tabcolsep}{1.5pt}%
      \begin{tabular}{@{}
        >{\raggedright\arraybackslash}p{\dimexpr\linewidth - 156pt - 8\tabcolsep\relax}
        >{\centering\arraybackslash}p{36pt}
        >{\centering\arraybackslash}p{36pt}
        >{\centering\arraybackslash}p{45pt}
        >{\centering\arraybackslash}p{39pt}
      @{}}
        \multicolumn{5}{@{}l}{\textbf{(c) Object Sequence Tracking Ablation}} \\
        \midrule[0.04em]
        Method & CD (cm)\,$\downarrow$ & ATE (m)\,$\downarrow$ & RPE$_t$ (cm)\,$\downarrow$ & RPE$_r$ ($^\circ$)\,$\downarrow$ \\
        \midrule[0.04em]
        \hc \textbf{Full Model} & \hc \textbf{0.760} & \hc \textbf{0.0149} & \hc \textbf{0.293} & \hc \textbf{2.990} \\
        w/o $\mathcal{L}_{\mathrm{align}}$ & 2.097 & 0.0432 & 0.479 & 4.872 \\
        w/o $\mathcal{L}_{\mathrm{smooth}}$ & 1.068 & 0.0243 & 0.788 & 79.942
      \end{tabular} \\
      \midrule[0.075em]
      \setlength{\tabcolsep}{1.5pt}%
      \begin{tabular}{@{}
        >{\raggedright\arraybackslash}p{\dimexpr\linewidth - 161pt - 10\tabcolsep\relax}
        >{\centering\arraybackslash}p{36pt}
        >{\centering\arraybackslash}p{37pt}
        >{\centering\arraybackslash}p{35pt}
        >{\centering\arraybackslash}p{27pt}
        >{\centering\arraybackslash}p{26pt}
      @{}}
        \multicolumn{6}{@{}l}{\textbf{(d) Video Efficiency Comparison (150-frame clip)}} \\
        \midrule[0.04em]
        Metric & \hc \textbf{StereoHOI} & Do as I Do & MagicHOI & HOLD & BIGS \\
        \midrule[0.04em]
        Time (min) $\downarrow$ & \hc \textbf{14.6} & 103.3 & 185.9 & 890.2 & 1,210 \\
        Peak Mem.\ $\downarrow$ & \hc 20,812 & 23,936 & 19,032 & 18,384 & \textbf{3,600}
      \end{tabular} \\
      \bottomrule
    \end{tabular}
  \end{minipage}
  \par\vspace{-0.6em}
\end{table*}

\section{Experiments}
\label{sec:experiments}

\subsection{Experimental Setup}
\label{sec:exp-setup}

\paragraph{Dataset and setup.}
We evaluate on two egocentric stereo benchmarks: HOT3D~\citep{banerjee2024hot3d} and SHOW3D~\citep{rim2026show3d}.
HOT3D is recorded with Project Aria (one central RGB and two lateral monochrome streams) and Quest~3 (two monochrome streams), while SHOW3D captures in-the-wild 3D hand-object interactions across indoor and outdoor scenes using a Quest~3 headset (two monochrome streams) paired with a multi-camera rig for 3D MANO annotation.
On Project Aria, we pair the central RGB camera (left reference) directly with the right monochrome camera as the stereo input.
For StereoHOI, Table~\ref{tab:sota_hand} reports both \emph{in-domain} results---trained jointly on SHOW3D (1,417 clips) and HOT3D (1,272 Aria and 1,242 Quest~3 clips)---and \emph{out-of-domain} transfer trained solely on the other benchmark, whereas Table~\ref{tab:ablation} trains it only on HOT3D for controlled ablations.
With the HaMeR backbone frozen, StereoHOI is trained on 8 NVIDIA L40 GPUs using AdamW~\citep{loshchilov2019decoupled}.
We test on HOT3D Aria (244 clips of 150 frames; split following StableHand~\citep{zeng2026stablehand}) and SHOW3D Quest~3 (272 clips of up to 150 frames) for single-frame evaluation, and on 20 continuous 150-frame clips per benchmark for video evaluation.

\paragraph{Evaluation metrics.}
\textit{(1) Single-frame hand}: we report camera-space joint/vertex errors (CS-J, CS-V)~\citep{chen2021camera,yang2025poem}, wrist-centered (R-J)~\citep{moon2020interhand26m,fan2023arctic} and $\mathrm{Sim}(3)$ Procrustes (PA-J)~\citep{pavlakos2024reconstructing,potamias2024wilor} joint errors (mm), wrist translation (CT, mm)~\citep{wang2026vidihand,liu2026ace} and geodesic orientation (GO, $^\circ$)~\citep{wang2026vidihand,liu2026ace}, and 2D end-point error (EPE, px on 256-crops)~\citep{zimmermann2017learning,wang2026vidihand}.
\textit{(2) Video hand tracking}: we report per-frame MPJPE~\citep{rim2026show3d,xu2026handflow}, first-two-frame (W-MP) and full-sequence (WA-MP) $\mathrm{Sim}(3)$ errors (mm; adapted from~\citep{shin2024wham,potamias2025hawor,zeng2026stablehand}), acceleration Jitter ($\text{mm/frame}^2$)~\citep{wang2026vidihand,liu2026ace}, and path-normalized Relative Trajectory Error (RTE, \%; adapted from~\citep{shin2024wham,yu2025dynhamr,potamias2025hawor}).
\textit{(3) Dynamic hand-object interaction}: for objects, we report Chamfer Distance (CD, cm on HOT3D; $\text{cm}^2$ on SHOW3D)~\citep{fan2024hold,on2025bigs,wang2025magichoi}, 10\,mm F-score (F-10)~\citep{tatarchenko2019single,fan2024hold,wang2025magichoi}, hand-relative $\text{CD}_h$ (cm; adapted from~\citep{fan2024hold,on2025bigs,wang2025magichoi}), centroid ATE (m), and Relative Pose Error ($\text{RPE}_t$ in cm, $\text{RPE}_r$ in $^\circ$)~\citep{sturm2012benchmark}; for physics, we compute winding-number~\citep{jacobson2013robust} max penetration depth (Pen-D, mm)~\citep{hasson2019learning,yang2021cpf} and volume (Pen-V, $\text{cm}^3$)~\citep{hasson2019learning,liu2025easyhoi}, contact recall (C-Rec, \%; adapted from~\citep{grady2021contactopt,morales2025choir}) and F1 (C-F1, \%; adapted from~\citep{morales2025choir}), and object-local contact slip (Slip, mm/f; adapted from~\citep{fan2023arctic,rempe2021humor}).

\subsection{Main Comparison}
\label{sec:exp-main}
\label{sec:exp-hand}
\label{sec:exp-hoi}

All published methods in Table~\ref{tab:sota_hand} are evaluated with their official code and weights, marked \emph{In-dom.}\ if trained on the target benchmark and \emph{OOD} otherwise. More visual comparisons are provided in the supplementary material.

\paragraph{3D hand reconstruction and tracking.}
Table~\ref{tab:sota_hand}a compares monocular models (WiLoR~\citep{potamias2024wilor}, Hamba~\citep{gong2024hamba}, HaMeR~\citep{pavlakos2024reconstructing}), video trackers (HaWoR~\citep{potamias2025hawor}, Dyn-HaMR~\citep{yu2025dynhamr}, StableHand~\citep{zeng2026stablehand}), and stereo UmeTrack~\citep{han2022umetrack}.
UmeTrack runs on calibrated monochrome stereo video (Aria SLAM on HOT3D; Quest~3 on SHOW3D) using a generic skeleton (no ground-truth bone lengths or 3D poses) from detected 2D boxes with online scale calibration.
Our monocular baseline \emph{HaMeR-FT (w/ $K$)} fine-tunes HaMeR's backbone and head in-domain on the left view with $K$ to regress metric wrist depth.
Both controlled stereo baselines take calibrated left-right images with intrinsics $K$ and extrinsics.
\emph{HaMeR-FT (tri.)} needs no extra training: it runs \emph{HaMeR-FT (w/ $K$)} independently on both views and triangulates their 2D keypoints via projection matrices for metric translation.
\emph{POEM-v2-FT} fine-tunes POEM-v2~\citep{yang2025poem} end-to-end under our 3D hand supervision (\emph{OOD} and \emph{In-dom.}), projecting local 3D points around its triangulated 2D keypoints into both views to fuse features.
StereoHOI leads in-domain single-frame ($8.26$ and $7.35\,\mathrm{mm}$ CS-J) and video tracking accuracy, and generalizes OOD ($20.17\,\mathrm{mm}$ on SHOW3D).
Trained only on Quest~3 (SHOW3D), OOD StereoHOI on Aria ($37.31\,\mathrm{mm}$) beats in-domain WiLoR while stronger in-domain monocular methods need video optimization or $K$, verifying its cross-camera generalization.
Compared with single-frame methods using $K$ (HaMeR-FT w/ $K$) and video methods combining $K$ with multi-frame temporal optimization (HaWoR, Dyn-HaMR, StableHand), StereoHOI performs better using only a single frame.
StereoHOI beats all stereo baselines: HaMeR-FT (tri.) lacks cross-view interaction under occlusion, and POEM-v2-FT overfits training camera geometry across headsets.

\paragraph{Dynamic 3D hand-object interaction.}
In Table~\ref{tab:sota_hand}b, we compare official monocular pipelines (HOLD~\citep{fan2024hold}, BIGS~\citep{on2025bigs}, MagicHOI~\citep{wang2025magichoi}, Do as I Do~\citep{paliwal2026do}) and two stereo baselines built on our stereo frontend (stereo-scaled MV-SAM3D meshes, FoundationStereo depth, DROID-SLAM poses, and masks): \emph{Do as I Do (Stereo)} feeds this stereo mesh and depth into its diffusion tracker while lifting in-domain HaWoR hands via stereo depth, and \emph{HaMeR-FT (tri.)~+~FP} pairs HaMeR-FT (tri.) hands with RGB-D FoundationPose~\citep{foundationposewen2024} on the same frontend.
StereoHOI outperforms all monocular and stereo baselines in-domain and \emph{OOD} on both 3D geometry ($0.76\,\mathrm{cm}$/$8.31\,\mathrm{cm}^2$ CD) and physical contact (${\sim}90\%$ C-Rec, low slip).
Monocular methods drift and interpenetrate under occlusion.
Among stereo baselines, boundary depth noise pushes hands off the surface in Do as I Do (Stereo), lowering penetration only by hovering, while single-anchor FoundationPose loses track under long occlusion.
Refining hands and multi-anchor objects in metric space recovers plausible interactions (Figure~\ref{fig:qualitative}).

\subsection{Ablation Studies}
\label{sec:exp-ablation}

In Table~\ref{tab:ablation}a, our full 24-layer model trained and tested solely on HOT3D achieves the lowest error ($10.77\,\mathrm{mm}$ CS-J, $8.21\,\mathrm{mm}$ CT). This HOT3D-only variant is slightly behind our joint HOT3D+SHOW3D model on HOT3D in Table~\ref{tab:sota_hand}a ($8.26\,\mathrm{mm}$), showing that adding SHOW3D data further improves StereoHOI as training data scales.
Lifting HaMeR with dense stereo depth (\emph{HaMeR + Stereo Depth Lift}) fails ($108.33\,\mathrm{mm}$ CS-J) as matching on smooth skin tracks dorsal surfaces rather than joints and bleeds into background clutter.
Among learned fusion designs, alternating intra/cross-view attention outperforms lightweight \emph{Shallow Late Concatenation} ($370.2$M vs.\ $96.2$M trainable parameters, which fuses views too late for non-local matching) and 24-layer baselines of similar or matched parameter count: \emph{Epipolar Cost Volume} ($323.0$M), where local correlation is ambiguous on textureless skin, and \emph{Grid-Aligned Token MLP} ($370.1$M), where large stereo disparities misalign same-cell tokens across views. Against parameter-matched \emph{Full Joint Self-Attention} ($370.2$M), which attends over concatenated left-right tokens in every layer, restricting half of our layers to single-view attention cuts attention compute by $25\%$ with slightly lower error.
Dropping the right view, duplicating the left, or zeroing the camera token ($\mathbf{q}_k = \mathbf{0}$) sharply degrades translation, showing binocular parallax and $(K, b)$ conditioning are jointly needed; prior tokens, residual decoding, and 24 layers (vs.\ 18 or 36) also help.
At the sequence level, $\mathcal{L}_T$ suppresses hand jitter while decoupled 2D keypoint alignment $\mathcal{L}_{\mathrm{KP}}$ preserves fast finger motion (Table~\ref{tab:ablation}b), and stereo-flow alignment $\mathcal{L}_{\mathrm{align}}$ with $\mathcal{L}_{\mathrm{smooth}}$ curbs object drift and orientation flips ($2.99^\circ$ vs.\ $79.94^\circ$ $\text{RPE}_r$, Table~\ref{tab:ablation}c).
Finally, direct metric alignment avoids per-clip neural or diffusion fitting, making StereoHOI $7.1\times$ faster than Do as I Do ($14.6$ vs.\ $103.3\,\mathrm{min}$, Table~\ref{tab:ablation}d) with lower peak memory.

\section{Conclusion}
\label{sec:conclusion}

We presented StereoHOI for metric 3D hand and HOI reconstruction from egocentric stereo videos. Adapting a frozen monocular foundation model to stereo pairs via alternating cross-view attention recovers metric hand pose and shape; a template-free video pipeline (binocular SLAM, stereo-scaled object reconstruction, and parallel spatiotemporal optimization) aligns them with objects in a shared metric space, outperforming monocular and multi-view baselines on HOT3D and SHOW3D in hand accuracy, tracking, object geometry, and physical plausibility.
Our model remains limited by the scale of calibrated stereo data, and sequence optimization takes minutes per clip; larger datasets and feed-forward multi-frame models are promising next steps.

\section*{LLM Usage Statement}
{\frenchspacing
In this work, we used generative AI tools (Gemini and Claude) to assist with writing and language polishing of the manuscript.
All text polished with these tools was reviewed and revised by the authors, and we take full responsibility for the final content of this work, including all text, claims, and artifacts produced with their assistance.\par}

{
    \small
    \bibliographystyle{ieeenat_fullname}
    \bibliography{main}
}

\clearpage
\setcounter{table}{0}
\setcounter{figure}{0}
\setcounter{equation}{0}
\renewcommand{\thetable}{S\arabic{table}}
\renewcommand{\thefigure}{S\arabic{figure}}
\renewcommand{\theequation}{S\arabic{equation}}
\renewcommand{\theHtable}{S\arabic{table}}
\renewcommand{\theHfigure}{S\arabic{figure}}
\renewcommand{\theHequation}{S\arabic{equation}}
\clearpage
\ifdefined\combinedpaper\else\hypersetup{hypertexnames=false}\setcounter{page}{1}\fi
\DeclareRobustCommand{\mainref}[1]{\ifdefined\combinedpaper\ref{#1}\else\ref*{#1}\fi}
\setcounter{dbltopnumber}{1}
\setlength{\dblfloatsep}{8pt plus 2pt minus 2pt}
\setlength{\dbltextfloatsep}{8pt plus 2pt minus 2pt}
\maketitlesupplementary
\appendix

\section{Temporal Sequence Optimization Details}
\label{sec:appendix-temporal}

This section details the two-stage hand optimizer and template-free object tracker summarized in \S\mainref{sec:method-temporal}.
Given a calibrated stereo video stream $(\mathbf{I}_l, \mathbf{I}_r)$, binocular DROID-SLAM~\citep{teed2021droid} runs on rectified stereo pairs to estimate continuous camera-to-world poses $\mathbf{T}_{w \leftarrow c, t} = (\mathbf{R}_{wc, t}, \mathbf{t}_{wc, t}) \in \mathrm{SE}(3)$.
We rescale its predicted camera translations to each headset's calibrated stereo baseline for true metric scale, leaving rotations unchanged.
Inside this shared metric frame, the hand and object branches refine their trajectories independently without CAD models or ground-truth poses: StereoHOI predicts per-frame metric MANO~\citep{romero2017embodied} hands from stereo crops, while the object branch reconstructs one rigid mesh with MV-SAM3D~\citep{li2026mvsam3d} and locks its metric scale from stereo depth before tracking its 6-DoF pose.

\subsection{Two-Stage Hand Trajectory Optimization}
\label{sec:appendix-temporal-hand}

\begin{figure*}[t]
  \centering
  \includegraphics[width=0.98\linewidth]{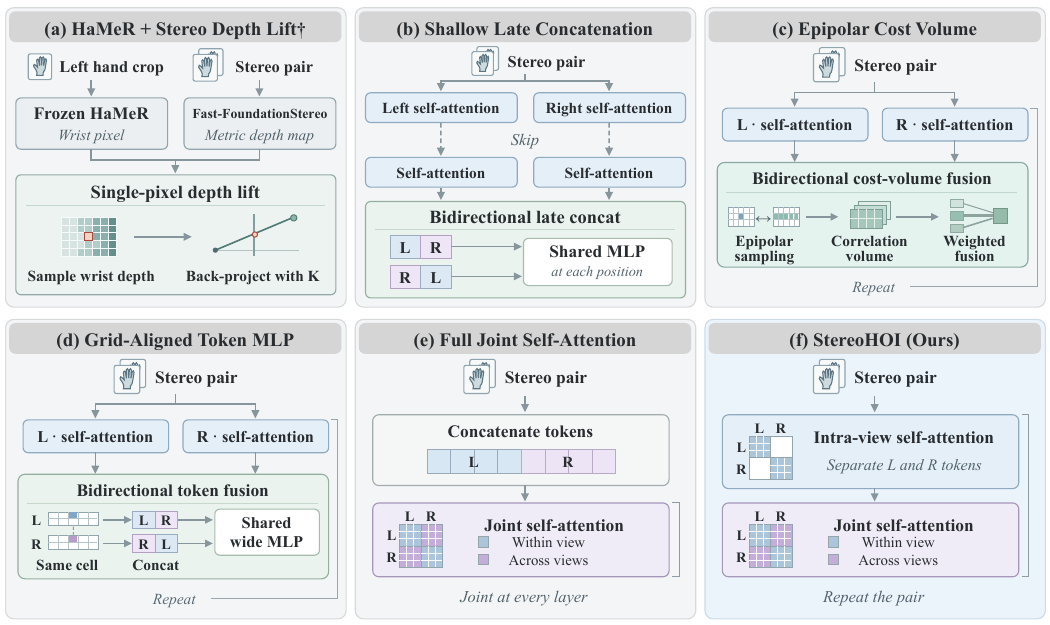}
  \caption{\textbf{Architecture comparison of the stereo fusion designs in Table~\mainref{tab:ablation}a.} Panel~(a) ($^\dagger$\,in Table~\mainref{tab:ablation}a) lifts frozen monocular HaMeR predictions with external stereo depth, whereas panels~(b)--(f) share the same frozen HaMeR model, stereo tokens, dual-branch decoder, and HOT3D training protocol across different cross-view fusion designs, with~(d)--(f) matched in depth and parameter count.}
  \label{fig:stereo-fusion-ablations}
\end{figure*}

StereoHOI recovers accurate metric hand depth on each frame, but frame-by-frame predictions still show slight temporal jitter.
We refine each hand trajectory in two stages.
First, bounded camera-space optimization aligns finger poses with 2D keypoints while smoothing motion across frames.
Second, $9$-frame world-space kinematic smoothing removes residual wrist jitter and head-motion shake.

\vspace{0.3em}\noindent\textbf{Stage 1: Camera-space bounded refinement.}
Keeping the predicted wrist rotation fixed, we optimize small offsets in wrist position $\Delta\mathbf{x}_t$, $15$ finger rotations $\Delta\boldsymbol{\theta}_{t,j}$, and shape $\Delta\boldsymbol{\beta}_t$ from StereoHOI's per-frame predictions.
After each step, we clamp updates within $\sigma_x = 5\,\mathrm{mm}$, $\sigma_\theta = 10^\circ$, and $\sigma_\beta = 0.5$ to stay close to the stereo estimate.
Over $N$ frames and contiguous three-frame triplets $\mathcal{T}$, we minimize
\begin{equation}
  \mathcal{L}_{\mathrm{hand}} = \mathcal{L}_{\mathrm{anchor}} + \lambda_T \mathcal{L}_T + \lambda_{\mathrm{KP}} \mathcal{L}_{\mathrm{KP}},
\end{equation}
with $\lambda_T = \lambda_{\mathrm{KP}} = 0.1$, using $500$ iterations of AdamW~\citep{loshchilov2019decoupled}.
The three terms are defined as
\begin{equation}
\begin{aligned}
  &\mathcal{L}_{\mathrm{anchor}} = \frac{1}{N}\sum_{t=1}^{N}\!\Bigg(
    \left\|\frac{\Delta\mathbf{x}_t}{\sigma_x}\right\|_2^2
    + \left\|\frac{\Delta\boldsymbol{\beta}_t}{\sigma_\beta}\right\|_2^2 \\[-0.25em]
    &\qquad\qquad + \frac{1}{15}\sum_{j=1}^{15}\left\|\frac{\Delta\boldsymbol{\theta}_{t,j}}{\sigma_\theta}\right\|_2^2
  \Bigg), \\
  &\mathcal{L}_T = \frac{1}{|\mathcal{T}|}\sum_{\mathcal{T}}\!\left(
    \left\|\frac{\mathbf{a}_{\mathrm{root}}}{\alpha_{\mathrm{root}}}\right\|_2^2
    + \frac{1}{16}\sum_{j=0}^{15}\left\|\frac{\mathbf{a}_{\mathrm{rot}, j}}{\alpha_{\mathrm{rot}}}\right\|_2^2
  \right), \\
  &\mathcal{L}_{\mathrm{KP}} = \frac{1}{|\mathcal{M}_{\mathrm{kp}}|}\sum_{\mathcal{M}_{\mathrm{kp}}}
    \rho\!\left(\left\|\frac{\pi(\mathbf{j}_{t,k}) - \mathbf{u}_{t,k}}{\boldsymbol{\sigma}_{\mathrm{crop}}}\right\|_2\right).
\end{aligned}
\end{equation}
Here, $\mathcal{L}_{\mathrm{anchor}}$ keeps the refined parameters close to the initial stereo predictions.
In $\mathcal{L}_T$, $\mathbf{a}_{\mathrm{root}}$ and $\mathbf{a}_{\mathrm{rot}, j}$ are the wrist linear and joint angular accelerations computed from frame timestamps, normalized by fixed acceleration scales $\alpha_{\mathrm{root}}$ and $\alpha_{\mathrm{rot}}$.
In $\mathcal{L}_{\mathrm{KP}}$, we project the 3D MANO joints $\pi(\mathbf{j}_{t,k})$ to match the predicted 2D keypoints $\mathbf{u}_{t,k}$ over visible joints $\mathcal{M}_{\mathrm{kp}}$, using the Charbonnier loss~\citep{charbonnier1997deterministic} $\rho(s) = \sqrt{1+s^2}-1$ normalized by the crop scale $\boldsymbol{\sigma}_{\mathrm{crop}}$.

\vspace{0.3em}\noindent\textbf{Stage 2: World-space kinematic smoothing.}
Because Stage~1 runs in camera space with a fixed wrist orientation, head motion still leaks into the wrist trajectory and frame-wise wrist rotations remain jittery.
Averaging 3D joint positions directly would distort rigid bone lengths, so Stage~2 smooths the hand parameters on the kinematic manifold instead.
We transform each wrist pose into the DROID-SLAM world frame, $\mathbf{x}_i^w = \mathbf{R}_{wc,i}\mathbf{x}_i + \mathbf{t}_{wc,i}$ and $\mathbf{R}_{i,0}^w = \mathbf{R}_{wc,i}\mathbf{R}_{i,0}$.
Over each frame's $9$-frame timestamp neighborhood $\mathcal{W}_i$, a quadratic Savitzky--Golay filter~\citep{savitzky1964smoothing} yields weights $\{w_{i,k}\}_{k \in \mathcal{W}_i}$ that remove high-frequency jitter without flattening curved fast gestures.
These weights smooth world wrist translation $\hat{\mathbf{x}}_i^w = \sum_{k \in \mathcal{W}_i} w_{i,k}\mathbf{x}_k^w$ in Euclidean space and smooth world wrist orientation $\mathbf{R}_{i,0}^w$ together with all $15$ local finger rotations $\{\mathbf{R}_{i,j}\}_{j=1}^{15}$ in local right-tangent $\mathrm{SO}(3)$ space:
\begin{equation}
  \hat{\mathbf{R}}_i = \mathbf{R}_i \operatorname{Exp}\!\left(
    \left[\sum_{k \in \mathcal{W}_i} w_{i,k}\,\operatorname{Log}(\mathbf{R}_i^\top \mathbf{R}_k)\right]_\times
  \right).
\end{equation}
We then map the smoothed wrist pose back to the left camera frame and re-decode the MANO mesh with the Stage~1 shape $\boldsymbol{\beta}_i$ fixed.

\subsection{Template-Free Object Reconstruction and Tracking}
\label{sec:appendix-temporal-object}

For manipulated objects without CAD models, we first build one rigid metric mesh for the entire sequence and then track its 6-DoF pose across frames in three steps.

\vspace{0.3em}\noindent\textbf{Step 1: Scale-locked mesh reconstruction.}
We estimate disparity $d$ on rectified stereo pairs with Fast-FoundationStereo~\citep{wen2026fast} (the real-time variant of FoundationStereo~\citep{wen2025stereo}) and convert it to metric depth $Z = f_x b / d$ using the calibrated focal length $f_x$ and baseline $b$.
We then select appearance-diverse keyframes with masked SSIM~\citep{wang2004image} and reconstruct canonical mesh candidates $\mathcal{M}_c$ using an entropy-only variant of MV-SAM3D~\citep{li2026mvsam3d}.
Instead of MV-SAM3D's multi-view Depth Anything~3 (DA3) frontend, we supply our calibrated stereo metric pointmaps for canonical mesh generation (with entropy-weighted multi-view fusion requiring no DA3 camera poses, while sequence camera poses come from binocular DROID-SLAM) and keep the candidate with the strongest silhouette and depth agreement.
Aligning $\mathcal{M}_c$ to back-projected stereo point clouds across clean frames $\mathcal{F}_{\mathrm{clean}}$ locks one sequence-wide metric scale factor via the median $95$th-percentile radius ratio around the centroid,
\begin{equation}
  s^* = \operatorname*{median}_{f \in \mathcal{F}_{\mathrm{clean}}}\!\left(\frac{r_{95}^{\mathrm{cloud}}(f)}{r_{95}^{\mathrm{mesh}}(f)}\right), \quad \mathcal{M} = s^*\mathcal{M}_c,
\end{equation}
keeping $\mathcal{M}$ rigid across the clip to eliminate temporal scale breathing.
While our standalone pipeline supports automatic SAM~3.1~\citep{carion2025sam3,meta2026sam31} masking, all HOI benchmarks (Tables~\mainref{tab:sota_hand}b, \mainref{tab:ablation}c, \ref{tab:suppl-phys-bench}--\ref{tab:suppl-phys-opt}) share matched ground-truth modal object masks across methods (zero GT CAD, poses, or hands) to isolate 3D tracking.

\begin{table*}[t]
  \centering
  \scriptsize
  \setlength{\tabcolsep}{1.8pt}
  \setlength{\aboverulesep}{2.0pt}
  \setlength{\belowrulesep}{2.2pt}
  \renewcommand{\arraystretch}{1.17}
  \caption{\textbf{Extended 3D physical contact and runtime on HOT3D and SHOW3D.} We evaluate on the same test split as Table~\mainref{tab:sota_hand}b in both predicted and ground-truth object frames (\emph{+ S} pairs each baseline with StereoHOI's object tracker). We report hovering distance (Hover, $\mathrm{mm}$), hovering rate above $5\,\mathrm{mm}$ (HovR@5, \%), signed contact error (C-Err, $\mathrm{mm}$), whole-hand contact recall (C-Rec, \%), five-finger and palm contact F1 (C-F1, \%), contact sliding speed (Slip, $\mathrm{mm/f}$), and runtime (Time, $\mathrm{min}$/clip). \textbf{Bold}: best; \underline{underlined}: best OOD.}
  \label{tab:suppl-phys-bench}
  \begin{tabular*}{\linewidth}{@{\extracolsep{\fill}}
    c l c
    cccc
    cccccc
    c
  @{}}
    \toprule
    & & & \multicolumn{4}{c}{\textbf{Predicted Space (Solidified)}} & \multicolumn{6}{c}{\textbf{GT-Object Space (Pred.\ Hand vs.\ GT CAD)}} & \textbf{Cost} \\
    \cmidrule(lr){4-7} \cmidrule(lr){8-13} \cmidrule(l){14-14}
    & Method & Dom. & Hover\,$\downarrow$ & HovR@5\,$\downarrow$ & C-Err\,$\downarrow$ & C-F1\,$\uparrow$ & Hover\,$\downarrow$ & HovR@5\,$\downarrow$ & C-Err\,$\downarrow$ & C-Rec\,$\uparrow$ & C-F1\,$\uparrow$ & Slip\,$\downarrow$ & Time\,$\downarrow$ \\
    \midrule
    \multirow{12}{*}{\rotatebox[origin=c]{90}{\textbf{HOT3D}}} & HOLD~\citep{fan2024hold} & \domood & 59.87 & 45.3 & 69.04 & 22.2 & 152.36 & 46.0 & 153.61 & 53.3 & 34.0 & 29.17 & 890.2 \\
     & BIGS~\citep{on2025bigs} & \domood & 81.25 & 47.8 & 90.77 & 19.2 & 137.29 & 48.4 & 138.54 & 51.9 & 37.1 & 29.02 & 1,210 \\
     & MagicHOI~\citep{wang2025magichoi} & \domood & \underline{2.65} & \underline{20.3} & \underline{10.13} & \underline{46.7} & 12.83 & 41.3 & 14.55 & \underline{57.1} & 34.0 & 6.81 & 185.9 \\
     & Do as I Do~\citep{paliwal2026do} & \domid & 7.87 & 30.5 & 12.21 & 36.0 & 3.64 & 19.3 & 7.19 & 58.3 & 60.2 & 5.44 & 103.3 \\
    \arrayrulecolor{black!28}\cmidrule{2-14}\arrayrulecolor{black}
     & Do as I Do (Stereo) & \domid & 45.73 & 46.4 & 50.74 & 28.1 & 34.55 & 36.9 & 38.94 & 41.8 & 42.2 & 16.15 & 95.2 \\
     & HaMeR-FT (tri.) + FP & \domid & 7.66 & 18.3 & 12.07 & 51.5 & 1.80 & 8.3 & 6.17 & 60.9 & 64.3 & 7.68 & \textbf{13.4} \\
    \arrayrulecolor{black!28}\cmidrule{2-14}\arrayrulecolor{black}
     & Do as I Do (Stereo) + S & \domid & 35.34 & 36.9 & 39.60 & 41.3 & 34.55 & 36.9 & 38.94 & 41.8 & 42.2 & 16.15 & 13.5 \\
     & POEM-v2-FT~\citep{yang2025poem} + S & \domid & 1.83 & 12.9 & 5.24 & 59.7 & 0.94 & 6.8 & 4.27 & 68.1 & 70.3 & 5.40 & 13.6 \\
     & HaMeR-FT (tri.) + S & \domid & 3.15 & 15.4 & 7.41 & 54.3 & 1.80 & 8.3 & 6.17 & 60.9 & 64.3 & 7.68 & 13.7 \\
     & \hc \textbf{StereoHOI} & \hc \domood & \hc 8.81 & \hc 33.3 & \hc 14.50 & \hc 35.3 & \hc \underline{6.40} & \hc \underline{24.8} & \hc \underline{12.25} & \hc 49.6 & \hc \underline{40.0} & \hc \underline{5.84} & \hc \underline{14.6} \\
     & \hc \textbf{StereoHOI} & \hc \domid & \hc \textbf{1.80} & \hc \textbf{11.9} & \hc \textbf{4.29} & \hc \textbf{65.6} & \hc \textbf{0.76} & \hc \textbf{3.6} & \hc \textbf{2.69} & \hc \textbf{76.9} & \hc \textbf{81.0} & \hc \textbf{3.15} & \hc 14.6 \\
    \arrayrulecolor{black!28}\cmidrule{2-14}\arrayrulecolor{black}
     & \textcolor{black!62}{\emph{GT Reference}} & \textcolor{black!55}{\emph{GT}} & \textcolor{black!62}{\emph{0.34}} & \textcolor{black!62}{\emph{0.9}} & \textcolor{black!62}{\emph{0.00}} & \textcolor{black!62}{\emph{98.5}} & \textcolor{black!62}{\emph{0.34}} & \textcolor{black!62}{\emph{0.9}} & \textcolor{black!62}{\emph{0.00}} & \textcolor{black!62}{\emph{79.2}} & \textcolor{black!62}{\emph{98.5}} & \textcolor{black!62}{\emph{1.47}} & \na \\
    \midrule
    \multirow{12}{*}{\rotatebox[origin=c]{90}{\textbf{SHOW3D}}} & HOLD~\citep{fan2024hold} & \domood & 0.18 & 0.5 & 13.59 & 39.9 & 2.32 & 11.6 & 10.24 & 37.2 & 37.3 & 5.76 & 890.2 \\
     & BIGS~\citep{on2025bigs} & \domood & \underline{\textbf{0.08}} & \underline{\textbf{0.0}} & 12.01 & 43.3 & 2.30 & 12.6 & 10.10 & 36.8 & 37.5 & 6.07 & 1,210 \\
     & MagicHOI~\citep{wang2025magichoi} & \domood & 1.01 & 4.9 & 10.06 & 38.4 & 3.60 & 14.4 & 11.25 & 36.3 & 36.1 & 6.27 & 185.9 \\
     & Do as I Do~\citep{paliwal2026do} & \domood & 8.64 & 33.5 & 14.47 & 34.2 & 3.20 & 16.5 & 9.66 & 51.9 & 42.1 & 8.50 & 103.3 \\
    \arrayrulecolor{black!28}\cmidrule{2-14}\arrayrulecolor{black}
     & Do as I Do (Stereo) & \domid & 38.91 & 52.2 & 45.45 & 21.3 & 18.76 & 35.4 & 24.82 & 43.2 & 34.2 & 17.45 & 95.2 \\
     & HaMeR-FT (tri.) + FP & \domid & 22.21 & 18.9 & 27.99 & 46.9 & 0.74 & 6.0 & 5.88 & 57.7 & 65.7 & 6.64 & \textbf{13.4} \\
    \arrayrulecolor{black!28}\cmidrule{2-14}\arrayrulecolor{black}
     & Do as I Do (Stereo) + S & \domid & 20.46 & 36.4 & 26.71 & 27.9 & 18.76 & 35.4 & 24.82 & 43.2 & 34.2 & 17.45 & 13.5 \\
     & POEM-v2-FT~\citep{yang2025poem} + S & \domid & 2.89 & 11.1 & 8.32 & 54.8 & 0.98 & 8.5 & 5.94 & 57.2 & 67.6 & 7.52 & 13.6 \\
     & HaMeR-FT (tri.) + S & \domid & 2.75 & 9.5 & 8.61 & 52.8 & 0.74 & 6.0 & 5.88 & 57.7 & 65.7 & 6.64 & 13.7 \\
     & \hc \textbf{StereoHOI} & \hc \domood & \hc 2.23 & \hc 6.5 & \hc \underline{7.86} & \hc \underline{56.3} & \hc \underline{\textbf{0.57}} & \hc \underline{4.1} & \hc \underline{5.86} & \hc \underline{62.7} & \hc \underline{64.1} & \hc \underline{5.17} & \hc \underline{14.6} \\
     & \hc \textbf{StereoHOI} & \hc \domid & \hc 2.57 & \hc 7.5 & \hc \textbf{6.85} & \hc \textbf{65.7} & \hc 0.64 & \hc \textbf{3.6} & \hc \textbf{3.79} & \hc \textbf{78.1} & \hc \textbf{80.3} & \hc \textbf{4.27} & \hc 14.6 \\
    \arrayrulecolor{black!28}\cmidrule{2-14}\arrayrulecolor{black}
     & \textcolor{black!62}{\emph{GT Reference}} & \textcolor{black!55}{\emph{GT}} & \textcolor{black!62}{\emph{0.53}} & \textcolor{black!62}{\emph{2.0}} & \textcolor{black!62}{\emph{0.00}} & \textcolor{black!62}{\emph{97.2}} & \textcolor{black!62}{\emph{0.53}} & \textcolor{black!62}{\emph{2.0}} & \textcolor{black!62}{\emph{0.00}} & \textcolor{black!62}{\emph{82.5}} & \textcolor{black!62}{\emph{97.2}} & \textcolor{black!62}{\emph{4.80}} & \na \\
    \bottomrule
  \end{tabular*}
\end{table*}

\vspace{0.3em}\noindent\textbf{Step 2: Multi-anchor initialization and selection.}
Under heavy occlusion, single-anchor tracking often locks onto wrong symmetry modes or mistakes head rotation for object motion.
We therefore run FoundationPose~\citep{foundationposewen2024} on the reconstructed mesh $\mathcal{M}$ from multiple clear anchor frames, launching bidirectional trajectories mapped into the static DROID-SLAM world frame ($\mathbf{T}_{w\leftarrow o, t} = \mathbf{T}_{w\leftarrow c, t}\mathbf{T}_{c\leftarrow o, t}$).
An $\mathrm{SO}(3)$ error-state Kalman filter (ESKF)~\citep{sola2017quaternion} suppresses sudden pose spikes, and Viterbi dynamic programming~\citep{viterbi1967error} selects the trajectory balancing silhouette IoU, stereo depth agreement, and smooth world motion, holding the nearest valid world pose statically under heavy occlusion.

\vspace{0.3em}\noindent\textbf{Step 3: Gated 6-DoF flow--depth refinement.}
Starting from the selected poses $\{(\mathbf{R}_t^{(0)}, \mathbf{t}_t^{(0)})\}$, we optimize small camera-frame pose updates $\mathbf{R}_t = \operatorname{Exp}([\mathbf{r}_t]_\times)\mathbf{R}_t^{(0)}$ and $\mathbf{t}_t = \mathbf{t}_t^{(0)} + \mathbf{t}'_t$ for $100$ Adam~\citep{kingma2015adam} steps.
Using bidirectional pyramidal Lucas--Kanade optical flow~\citep{lucas1981iterative,bouguet2001pyramidal} filtered by forward--backward consistency~\citep{kalal2010forward}, we lift matched object points to 3D via stereo depth and minimize
\begin{equation}
  \mathcal{L}_{\mathrm{obj}} = \mathcal{L}_{\mathrm{align}} + \mathcal{L}_{\mathrm{anchor}} + \mathcal{L}_{\mathrm{smooth}}.
\end{equation}
Here, $\mathcal{L}_{\mathrm{align}}$ enforces 2D flow reprojection and 3D stereo-depth consistency across rigidly transported object points.
The anchor term $\mathcal{L}_{\mathrm{anchor}}$ enforces positive depth and keeps updates within a bounded trust region around the initial poses.
Finally, $\mathcal{L}_{\mathrm{smooth}}$ penalizes world-frame translation and rotation accelerations together with sudden angular steps, weighted higher under occlusion.
Updated poses are accepted only if silhouette IoU, stereo depth, and motion smoothness do not degrade; otherwise the initial trajectory is kept.

\section{Stereo Fusion Architecture Comparisons}
\label{sec:appendix-fusion}

Figure~\ref{fig:stereo-fusion-ablations} summarizes the six stereo fusion designs evaluated in Table~\mainref{tab:ablation}a.
Except for the modular depth-lift baseline in~(a), all five architectures~(b)--(f) share the same frozen HaMeR~\citep{pavlakos2024reconstructing} model, camera and prior tokens, dual-branch decoder, and six-epoch HOT3D training setup to compare cross-view fusion designs, with~(d)--(f) matched in depth ($24$ layers) and trainable parameter count (${\sim}370$M).

\vspace{0.25em}\noindent\textbf{(a) HaMeR + Stereo Depth Lift.}
This modular baseline runs frozen monocular HaMeR on the left crop to predict a relative 3D hand and 2D wrist pixel, samples an external Fast-FoundationStereo~\citep{wen2026fast} depth map at that pixel, and back-projects the wrist with $\mathbf{K}$.
Because dense stereo depth often hits dorsal skin or background clutter rather than the internal wrist joint, anchoring the wrist to external depth causes severe translation drift ($108.33\,\mathrm{mm}$ CS\mbox{-}J).

\vspace{0.25em}\noindent\textbf{(b) Shallow Late Concatenation ($96.2$M trainable).}
Each view passes separately through only two self-attention layers, skipping the middle layers.
At the end, tokens at the same grid cell are concatenated in both orders ($[\mathbf{L}, \mathbf{R}]$ for the left view and $[\mathbf{R}, \mathbf{L}]$ for the right) and fed into a shared MLP.
Because the views interact only once at the end and only at the same cell, the model struggles to match hand parts shifted across views ($12.09\,\mathrm{mm}$ CS\mbox{-}J).

\begin{table*}[t]
  \centering
  \scriptsize
  \setlength{\tabcolsep}{2.0pt}
  \setlength{\aboverulesep}{1.8pt}
  \setlength{\belowrulesep}{2.0pt}
  \renewcommand{\arraystretch}{1.14}
  \caption{\textbf{Coupled contact--penetration ablation on HOT3D and SHOW3D.} Starting from our default decoupled StereoHOI predictions ($20$ clips each), we evaluate optional contact and penetration refinement on \textbf{(a)} hand--object trajectory accuracy and \textbf{(b)} 3D physical plausibility. Metrics follow Tables~\mainref{tab:sota_hand}b and~\ref{tab:suppl-phys-bench}, with PenR@5 in \%. Shaded: default; \textbf{bold}: best.}
  \label{tab:suppl-phys-opt}
  \begin{tabular*}{\linewidth}{@{\extracolsep{\fill}}clcccccccccccc@{}}
    \toprule
    \multicolumn{2}{@{}l}{\textbf{(a) 3D Hand \& Object Accuracy}} & \multicolumn{6}{c}{\textbf{Video Hand Tracking}} & \multicolumn{6}{c@{}}{\textbf{3D Object Trajectory}} \\
    \cmidrule(lr){3-8} \cmidrule(l){9-14}
    & Configuration & MPJPE\,$\downarrow$ & W-MP\,$\downarrow$ & WA-MP\,$\downarrow$ & Jitter\,$\downarrow$ & Accel\,$\downarrow$ & RTE\,$\downarrow$ & CD\,$\downarrow$ & F-10\,$\uparrow$ & $\mathrm{CD}_h$\,$\downarrow$ & ATE\,$\downarrow$ & $\mathrm{RPE}_t$\,$\downarrow$ & $\mathrm{RPE}_r$\,$\downarrow$ \\
    \midrule
    \multirow{4}{*}{\rotatebox[origin=c]{90}{\textbf{HOT3D}}} & \hc \textbf{Decoupled (Default)} & \hc \textbf{8.02} & \hc \textbf{13.46} & \hc \textbf{7.36} & \hc 4.06 & \hc 3.61 & \hc \textbf{1.62} & \hc 0.764 & \hc 0.7813 & \hc 1.004 & \hc 0.0143 & \hc 0.293 & \hc 2.99 \\
    & + Repulsion & 8.68 & 15.41 & 7.83 & 3.12 & 2.60 & 1.64 & 0.764 & 0.7813 & 0.999 & 0.0143 & 0.293 & 2.99 \\
    & + Repulsion \& Contact/Slip & 8.73 & 15.44 & 7.90 & 3.06 & 2.54 & 1.64 & 0.764 & 0.7813 & 0.997 & 0.0143 & 0.293 & 2.99 \\
    & + Joint Hand--Object & 8.62 & 15.21 & 7.80 & \textbf{2.87} & \textbf{2.35} & 1.64 & \textbf{0.760} & \textbf{0.7834} & \textbf{0.995} & \textbf{0.0142} & \textbf{0.254} & \textbf{2.65} \\
    \midrule
    \multirow{4}{*}{\rotatebox[origin=c]{90}{\textbf{SHOW3D}}} & \hc \textbf{Decoupled (Default)} & \hc \textbf{6.29} & \hc \textbf{10.17} & \hc \textbf{6.10} & \hc 3.69 & \hc \textbf{3.56} & \hc \textbf{0.83} & \hc 13.783 & \hc \textbf{0.7836} & \hc \textbf{1.186} & \hc 0.0056 & \hc 0.356 & \hc 2.59 \\
    & + Repulsion & 7.13 & 11.19 & 6.96 & 3.48 & 3.77 & 0.87 & 13.783 & \textbf{0.7836} & 1.218 & 0.0056 & 0.356 & 2.59 \\
    & + Repulsion \& Contact/Slip & 7.22 & 11.30 & 7.15 & 3.45 & 3.79 & 0.88 & 13.783 & \textbf{0.7836} & 1.215 & 0.0056 & 0.356 & 2.59 \\
    & + Joint Hand--Object & 7.13 & 11.23 & 7.03 & \textbf{3.28} & 3.64 & 0.86 & \textbf{13.769} & 0.7824 & 1.219 & 0.0056 & \textbf{0.347} & \textbf{2.50} \\
    \bottomrule
  \end{tabular*}
  \vspace{1.8mm}

  \setlength{\tabcolsep}{1.6pt}
  \begin{tabular*}{\linewidth}{@{\extracolsep{\fill}}clccccccccccccc@{}}
    \toprule
    \multicolumn{2}{@{}l}{\textbf{(b) Direct 3D Physics}} & \multicolumn{9}{c}{\textbf{Predicted Space (Pred.\ Hand vs.\ Pred.\ Obj.)}} & \multicolumn{4}{c@{}}{\textbf{GT-Object Space}} \\
    \cmidrule(lr){3-11} \cmidrule(l){12-15}
    & Configuration & Pen-D\,$\downarrow$ & Pen-V\,$\downarrow$ & PenR@5\,$\downarrow$ & Hover\,$\downarrow$ & HovR@5\,$\downarrow$ & C-Err\,$\downarrow$ & C-Rec\,$\uparrow$ & C-F1\,$\uparrow$ & Slip\,$\downarrow$ & Pen-D\,$\downarrow$ & Hover\,$\downarrow$ & C-Err\,$\downarrow$ & C-F1\,$\uparrow$ \\
    \midrule
    \multirow{4}{*}{\rotatebox[origin=c]{90}{\textbf{HOT3D}}} & \hc \textbf{Decoupled (Default)} & \hc 5.08 & \hc 1.70 & \hc 45.8 & \hc \textbf{1.80} & \hc 11.9 & \hc \textbf{4.29} & \hc 69.6 & \hc 65.6 & \hc 4.74 & \hc 5.53 & \hc 0.76 & \hc \textbf{2.69} & \hc \textbf{81.0} \\
    & + Repulsion & \textbf{0.76} & \textbf{0.35} & \textbf{4.8} & 3.33 & 14.8 & 8.45 & 88.6 & 63.9 & 5.30 & \textbf{3.14} & 1.23 & 4.41 & 73.1 \\
    & + Repulsion \& Contact/Slip & 1.19 & 0.41 & 6.0 & 1.89 & \textbf{3.7} & 6.94 & 96.6 & \textbf{76.3} & 4.12 & 4.23 & 0.69 & 4.31 & 75.2 \\
    & + Joint Hand--Object & 1.18 & 0.39 & 5.7 & 1.86 & 3.8 & 6.93 & \textbf{96.7} & 76.0 & \textbf{3.91} & 4.13 & \textbf{0.68} & 4.28 & 76.2 \\
    \midrule
    \multirow{4}{*}{\rotatebox[origin=c]{90}{\textbf{SHOW3D}}} & \hc \textbf{Decoupled (Default)} & \hc 6.01 & \hc 2.96 & \hc 50.5 & \hc \textbf{2.57} & \hc 7.5 & \hc \textbf{6.85} & \hc 69.1 & \hc 65.7 & \hc 5.70 & \hc 5.71 & \hc \textbf{0.64} & \hc \textbf{3.79} & \hc \textbf{80.3} \\
    & + Repulsion & \textbf{1.24} & 0.57 & 8.6 & 4.36 & 15.3 & 9.64 & 89.2 & 61.0 & 5.96 & \textbf{2.38} & 1.67 & 5.82 & 72.9 \\
    & + Repulsion \& Contact/Slip & 1.47 & 0.60 & 9.4 & 3.35 & \textbf{4.6} & 8.86 & 95.2 & \textbf{68.4} & 5.23 & 2.96 & 1.17 & 5.50 & 73.8 \\
    & + Joint Hand--Object & 1.32 & \textbf{0.53} & \textbf{7.7} & 3.43 & 4.7 & 8.96 & \textbf{96.0} & 67.8 & \textbf{5.11} & 3.09 & 1.16 & 5.45 & 74.1 \\
    \bottomrule
  \end{tabular*}
\end{table*}

\vspace{0.25em}\noindent\textbf{(c) Epipolar Cost Volume ($323.0$M).}
This variant alternates $12$ within-view self-attention layers with $12$ epipolar fusion layers.
In each fusion layer, features from the other view are sampled along the epipolar line at $64$ depth bins to build a correlation volume, smoothed with small 2D convolutions, and combined by weighted averaging to update both views.
Matching only along 1D epipolar lines easily fails on smooth skin and partially occluded fingers ($11.85\,\mathrm{mm}$ CS\mbox{-}J).

\vspace{0.25em}\noindent\textbf{(d) Grid-Aligned Token MLP ($370.1$M).}
Matching our parameter count, this design alternates $12$ within-view self-attention layers with $12$ wide MLP fusion layers.
Each fusion layer concatenates left and right tokens at the same grid cell in both orders ($[\mathbf{L}, \mathbf{R}]$ and $[\mathbf{R}, \mathbf{L}]$) and passes them through a shared wide MLP.
Because hands shift horizontally between left and right views with depth, pairing the same cell mixes mismatched hand parts ($11.42\,\mathrm{mm}$ CS\mbox{-}J).

\vspace{0.25em}\noindent\textbf{(e) Full Joint Self-Attention ($370.2$M).}
All left and right tokens are concatenated once at the start and passed through $24$ layers of full joint self-attention across both views.
Every token can attend to every token in both views at every layer, but mixing within-view and cross-view attention everywhere costs $33\%$ more attention compute and slightly hurts accuracy ($11.24$ vs.\ $10.77\,\mathrm{mm}$ CS\mbox{-}J).

\vspace{0.25em}\noindent\textbf{(f) StereoHOI (Ours, $370.2$M).}
Our model alternates $12$ within-view self-attention layers (processing left and right tokens separately) with $12$ joint cross-view attention layers.
The within-view layers first build clean single-view hand features, and the cross-view layers then match them globally across any horizontal shift.
This achieves the lowest error while using $25\%$ less attention compute than full joint attention ($10.77\,\mathrm{mm}$ CS\mbox{-}J, $8.21\,\mathrm{mm}$ CT).

\section{Extended Physical Plausibility and Coupled Contact--Penetration Analysis}
\label{sec:appendix-physics}

Beyond Table~\mainref{tab:sota_hand}b, we expand our physical evaluation on HOT3D~\citep{banerjee2024hot3d} and SHOW3D~\citep{rim2026show3d} with hovering distance, severe failure rates ($> 5\,\mathrm{mm}$), and signed contact error in both predicted and ground-truth object frames (\S\ref{sec:appendix-physics-bench}).
We then ablate an optional zero-ground-truth coupled hand--object optimizer on top of our decoupled pipeline (\S\ref{sec:appendix-physics-opt}).

\subsection{Extended Direct Physics Evaluation Across HOT3D and SHOW3D}
\label{sec:appendix-physics-bench}

\begin{table*}[t]
  \centering
  \scriptsize
  \setlength{\tabcolsep}{3.0pt}
  \setlength{\aboverulesep}{1.5pt}
  \setlength{\belowrulesep}{1.7pt}
  \renewcommand{\arraystretch}{1.04}
  \caption{\textbf{Zero-shot evaluation on STB~\citep{zhang2017hand}} ($12$ sequences, $18{,}000$ frames). None of the $11$ methods train on STB in their published training sets or our fine-tuning splits. Metrics and input tags follow Table~\mainref{tab:sota_hand}a across the $20$ finger joints ($^\dagger$UmeTrack evaluates $19/20$ mapped joints). \textbf{Bold}: best; \underline{underlined}: second best.}
  \label{tab:suppl-stb-ood}
  \begin{tabular*}{\linewidth}{@{\extracolsep{\fill}}llccccc@{\hspace{10pt}}ccccc@{}}
    \toprule
    & & \multicolumn{5}{c}{\textbf{Single-Frame Hand}} & \multicolumn{5}{c}{\textbf{Video Hand Tracking}} \\
    \cmidrule(lr){3-7} \cmidrule(l){8-12}
    \textcolor{black!70}{Input} & \textcolor{black!70}{Method} & CS-J\,$\downarrow$ & R-J\,$\downarrow$ & PA-J\,$\downarrow$ & CT\,$\downarrow$ & EPE\,$\downarrow$ & MPJPE\,$\downarrow$ & W-MP\,$\downarrow$ & WA-MP\,$\downarrow$ & Jitter\,$\downarrow$ & RTE (\%)\,$\downarrow$ \\
    \midrule
    \multirow{7}{*}{Monocular}
     & WiLoR~\citep{potamias2024wilor} & 45.39 & \underline{11.26} & \textbf{8.63} & 43.62 & 12.17 & \na & \na & \na & \na & \na \\
     & Hamba~\citep{gong2024hamba} & 44.64 & 11.45 & \underline{8.75} & 42.76 & 12.72 & \na & \na & \na & \na & \na \\
     & HaWoR\mtag{V,K}~\citep{potamias2025hawor} & 65.08 & 15.05 & 10.91 & 63.06 & 16.56 & 65.08 & 33.87 & 22.14 & 11.69 & 4.73 \\
     & Dyn-HaMR\mtag{V,K}~\citep{yu2025dynhamr} & 40.24 & \textbf{11.18} & 9.38 & 38.09 & \textbf{8.71} & 40.24 & 32.32 & 20.91 & 4.37 & 4.57 \\
     & StableHand\mtag{V,K}~\citep{zeng2026stablehand} & \na & \na & \na & \na & \na & 97.09 & 50.54 & 32.21 & \underline{1.86} & 7.12 \\
     & HaMeR~\citep{pavlakos2024reconstructing} & 46.04 & 11.46 & 9.00 & 44.23 & 11.96 & 46.04 & 35.11 & 21.86 & 6.15 & 5.51 \\
     & HaMeR-FT (w/ $K$)\mtag{K} & 92.43 & 12.89 & 9.29 & 91.70 & 11.90 & 92.43 & 31.09 & 20.25 & 8.80 & 4.22 \\
    \midrule
    \multirow{4}{*}{Stereo}
     & UmeTrack$^\dagger$\mtag{V,K}~\citep{han2022umetrack} & 23.14 & 14.34 & 9.71 & 18.33 & 18.09 & 23.14 & 20.88 & 15.56 & 2.29 & 1.85 \\
     & HaMeR-FT (tri.)\mtag{K} & \underline{15.92} & 12.89 & 9.29 & \underline{9.23} & 12.53 & \underline{15.92} & \underline{15.39} & \underline{12.39} & 6.75 & \underline{1.82} \\
     & POEM-v2-FT\mtag{K}~\citep{yang2025poem} & 58.81 & 21.99 & 17.20 & 53.40 & 24.59 & 58.81 & 39.57 & 26.75 & 16.23 & 4.09 \\
     & \hc \textbf{StereoHOI (Ours)}\mtag{K} & \hc \textbf{14.88} & \hc 12.58 & \hc 9.13 & \hc \textbf{7.59} & \hc \underline{11.41} & \hc \textbf{14.79} & \hc \textbf{13.90} & \hc \textbf{11.25} & \hc \textbf{0.77} & \hc \textbf{1.26} \\
    \bottomrule
  \end{tabular*}
\end{table*}

Table~\ref{tab:suppl-phys-bench} evaluates hand--object contact in both predicted and ground-truth object frames, alongside per-clip runtime.
On the same test split as Table~\mainref{tab:sota_hand}b (Dynamic 3D HOI), StereoHOI achieves the best C-Err and C-F1 in both frames as well as the lowest GT-space Slip and highest GT-space C-Rec.
By anchoring both hand and object trajectories to calibrated stereo depth, StereoHOI keeps penetration and hovering balanced simultaneously, achieving $4.29$/$6.85\,\mathrm{mm}$ C-Err and $65.6\%$/$65.7\%$ C-F1 in predicted space ($81.0\%$/$80.3\%$ against GT CAD).

In the \emph{+ S} controls, pairing stereo hand baselines with StereoHOI's exact object trajectory still trails StereoHOI, showing that stereo hand accuracy drives the contact gains.
Finally, StereoHOI and the other non-diffusion stereo pipelines finish a $150$-frame clip in $13$--$15\,\mathrm{min}$, vs.\ $95$--$1{,}210\,\mathrm{min}$ for diffusion and single-view neural baselines.

\subsection{Coupled Contact--Penetration Optimization Ablation}
\label{sec:appendix-physics-opt}

Our default pipeline refines hands and objects independently (\S\mainref{sec:method-temporal}).
To test explicit coupling without ground truth, we add an optional post-refinement pass initialized from our decoupled in-domain predictions (Table~\ref{tab:suppl-phys-opt}).
Using the signed distance field of the solidified predicted object mesh, we run $200$ AdamW~\citep{loshchilov2019decoupled} steps for small bounded hand updates (keeping hand shape $\boldsymbol{\beta}$ fixed), and optionally small object pose updates in the joint variant.
Beyond anchor and temporal smoothness terms, the loss adds penetration repulsion, nearby contact attraction, and surface slip regularization.

Table~\ref{tab:suppl-phys-opt} shows a clear trade-off across both benchmarks.
Adding \emph{+~Repulsion} alone sharply cuts penetration in both spaces (Predicted-Space PenR@5 drops from $45.8\%$ to $4.8\%$ on HOT3D and from $50.5\%$ to $8.6\%$ on SHOW3D), yet pushes hands off the object surface and degrades Predicted-Space C-F1 ($65.6 \rightarrow 63.9$, $65.7 \rightarrow 61.0$) and Slip.
Adding \emph{+~Repulsion \& Contact/Slip} or \emph{+~Joint Hand--Object} recovers and improves Predicted-Space C-Rec, C-F1, and Slip while keeping penetration low.
However, because reconstructed meshes still have small shape and pose errors, pulling accurate stereo hands toward the predicted surface introduces slight hand drift ($0.6$--$0.9\,\mathrm{mm}$ MPJPE, $1.0$--$2.0\,\mathrm{mm}$ W-MP; Table~\ref{tab:suppl-phys-opt}a) and degrades GT-Object Space C-Err and C-F1.
We therefore keep the decoupled pipeline as our default (Tables~\mainref{tab:sota_hand}b, \ref{tab:suppl-phys-bench}, and Figs.~\ref{fig:qualitative-hoi-physics}--\ref{fig:qualitative-failures}) and illustrate the optional \emph{+~Joint Hand--Object} post-processor in the companion interactive video showcase when low-penetration visual alignment is prioritized.

\section{Zero-Shot Cross-Rig Generalization on STB}
\label{sec:appendix-stb}

In Table~\mainref{tab:sota_hand}a, our OOD splits test SHOW3D (Quest~3) to HOT3D-Aria ($37.31\,\mathrm{mm}$ CS-J) and HOT3D to SHOW3D ($20.17\,\mathrm{mm}$ CS-J).
To test an unseen third-person rig, we evaluate zero-shot on STB~\citep{zhang2017hand} (Bumblebee2, $120.1\,\mathrm{mm}$ baseline, $f = 822.8\,\mathrm{px}$; Table~\ref{tab:suppl-stb-ood}).
None of the $11$ methods list STB in their published training sets or our fine-tuning splits, yet their training scales differ sharply.
HaMeR~\citep{pavlakos2024reconstructing} and Hamba~\citep{gong2024hamba} train on ${\sim}2.7$M monocular samples across $10$ datasets, including FreiHAND~\citep{zimmermann2019freihand}, InterHand2.6M~\citep{moon2020interhand26m}, DexYCB~\citep{chao2021dexycb}, and HO3D~\citep{hampali2020honnotate}.
WiLoR~\citep{potamias2024wilor} scales to ${\sim}4.2$M images across $14$ datasets, including HOT3D and ARCTIC~\citep{fan2023arctic}.
Among video and multi-view baselines, Dyn-HaMR~\citep{yu2025dynhamr} initializes from HaMeR, HaWoR~\citep{potamias2025hawor} pairs a WiLoR backbone with HOT3D-trained motion infilling, StableHand~\citep{zeng2026stablehand} builds on WiLoR with HOT3D and ARCTIC, and UmeTrack~\citep{han2022umetrack} trains on real and synthetic multi-view data from a $53$-user real corpus.
In contrast, StereoHOI freezes HaMeR's articulation priors and trains only its stereo branch on egocentric HOT3D and SHOW3D data, with no third-person views.

\begin{figure*}[p]
  \centering
  \setlength{\abovecaptionskip}{5pt}
  \includegraphics[trim=0 4pt 0 17.5pt,clip,width=0.84\linewidth]{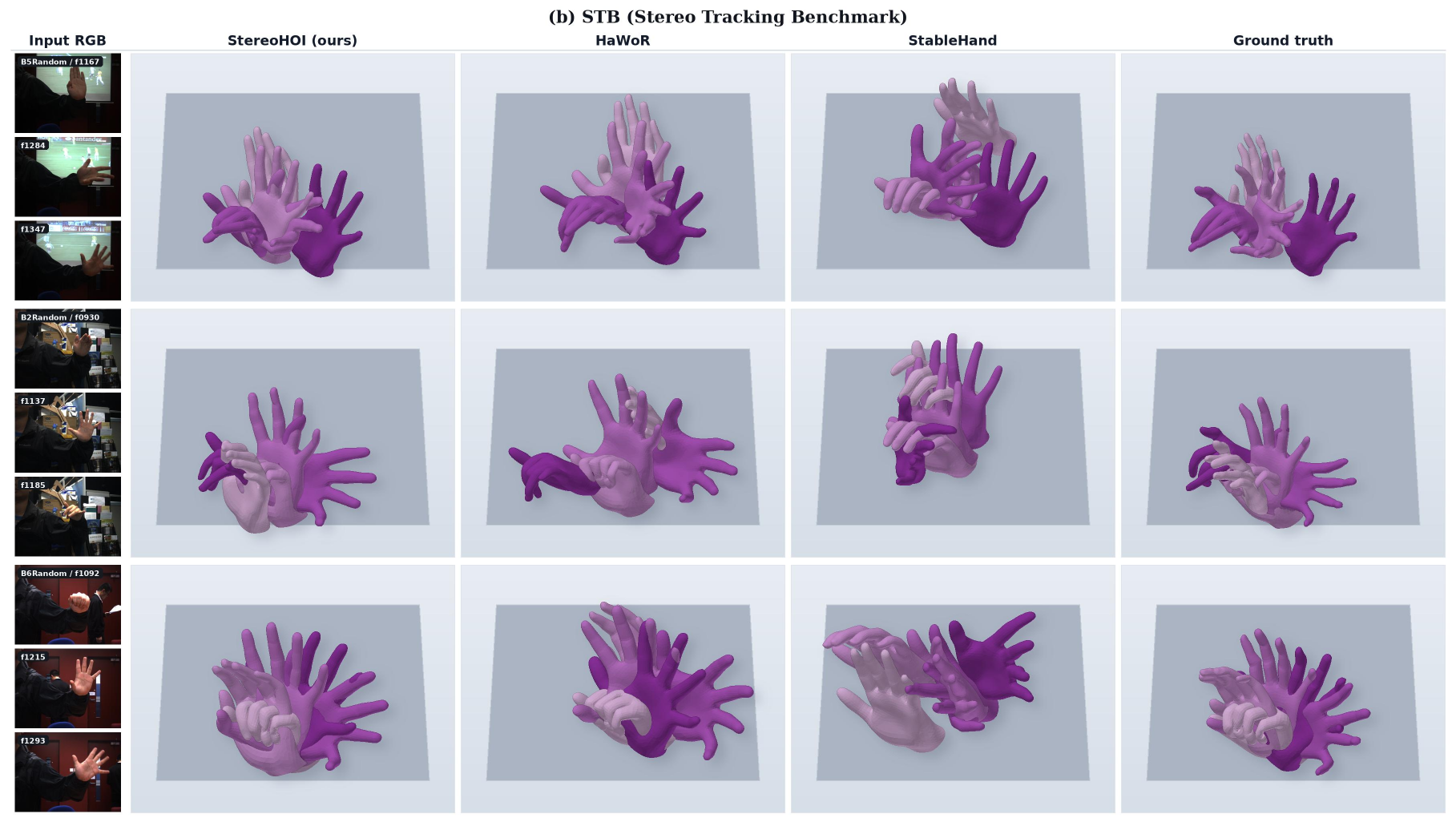}
  \caption{\textbf{Zero-shot 3D hand tracking on STB~\citep{zhang2017hand}.} Each row shows three reference input frames and five superimposed 3D poses over time (light to dark purple) in the same 3D space with no alignment. Monocular baselines (HaWoR, StableHand) drift in depth, whereas \textbf{StereoHOI} matches Ground truth.}
  \label{fig:suppl-stb-qualitative}
  \vspace{8pt}
  \includegraphics[width=0.96\linewidth]{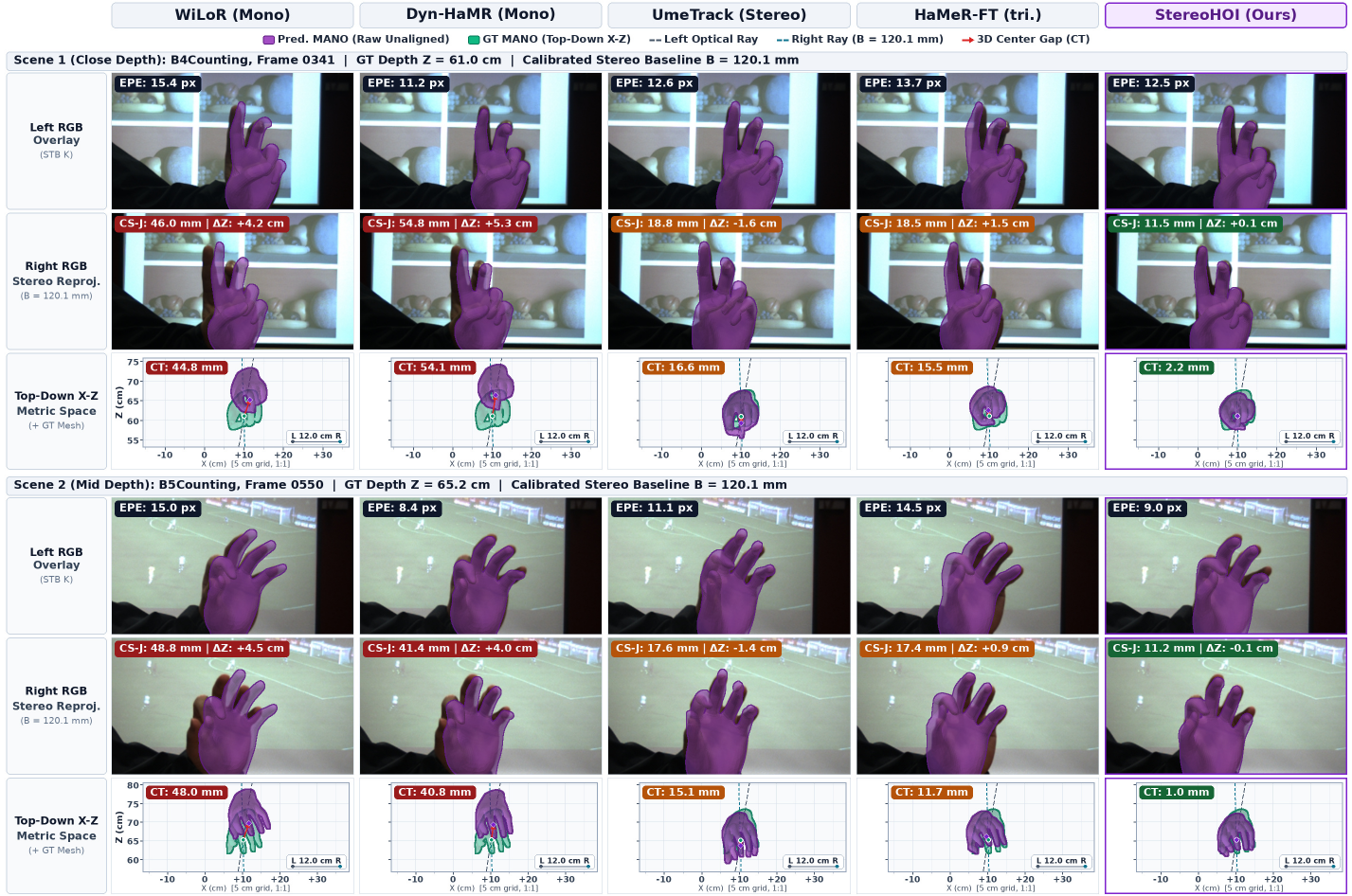}
  \caption{\textbf{Absolute depth and scale accuracy on STB~\citep{zhang2017hand}.} We project each method's raw 3D prediction (no alignment) onto both stereo images and a top-down view with the green Ground truth hand. Monocular methods align well in the left view, yet shift off the hand in the right view due to wrong depth, whereas \textbf{StereoHOI} aligns tightly with both views and Ground truth.}
  \label{fig:suppl-stb-abs-scale}
\end{figure*}

Despite large training sets, monocular models keep strong local pose (R-J, PA-J, EPE) yet suffer large 3D camera-space joint error ($40$--$97\,\mathrm{mm}$ CS-J/MPJPE), dominated by global translation and depth drift ($38$--$92\,\mathrm{mm}$ CT in Table~\ref{tab:suppl-stb-ood}; $33$--$90\,\mathrm{mm}$ mean $|\Delta Z|$ across all $18{,}000$ frames vs.\ $6.0\,\mathrm{mm}$ for StereoHOI), as single-view depth priors break on STB's unseen rig.
Direct camera-space regression on headsets worsens this overfitting in HaMeR-FT (w/ $K$) ($92.43$ vs.\ $46.04\,\mathrm{mm}$), while POEM-v2-FT ($58.81\,\mathrm{mm}$) degrades under unstable two-view root triangulation on the unseen rig.
UmeTrack regresses 3D hands implicitly from stereo features ($23.14\,\mathrm{mm}$ CS-J on $19/20$ mapped finger joints), so it still drifts on an unseen camera.
HaMeR-FT (tri.) instead triangulates independent left--right 2D predictions to avoid depth collapse, yet single-view noise leaves higher error and jitter ($6.75$ vs.\ $0.77\,\mathrm{mm/f}^2$).
Combining cross-view fusion with epipolar triangulation lets StereoHOI transfer stereo geometry to STB's unseen camera and $120.1\,\mathrm{mm}$ baseline.
It leads all stereo methods on every metric ($14.88\,\mathrm{mm}$ CS-J, $7.59\,\mathrm{mm}$ CT) and ranks first on all five video metrics.
Qualitatively, monocular baselines drift in depth across clips (Figure~\ref{fig:suppl-stb-qualitative}) and shift off the hand in the right stereo view despite clean left-view alignment (Figure~\ref{fig:suppl-stb-abs-scale}), whereas StereoHOI matches ground truth.

\section{Baseline Implementation Details}
\label{sec:appendix-baselines}

\noindent\textbf{Hand baselines.}
We run official pretrained UmeTrack~\citep{han2022umetrack} weights without fine-tuning on calibrated stereo video (Aria SLAM on HOT3D; Quest~3 on SHOW3D).
To keep evaluation strictly ground-truth-free, we replace ground-truth 3D initialization and per-subject bone lengths with detected 2D boxes and UmeTrack's generic skeleton with online scale calibration.

Official HaMeR~\citep{pavlakos2024reconstructing} assumes a fixed virtual focal length rather than real headset intrinsics.
For \textbf{HaMeR-FT (w/ $K$)}, we feed left-view intrinsics $\mathbf{K}$, add a metric wrist-depth head, and fine-tune the full ViT-H/16 backbone and MANO head under our 2D/3D hand losses.
\textbf{HaMeR-FT (tri.)} reuses these in-domain weights at test time with no extra training.
It predicts local 3D pose and 2D keypoints on the left crop, projects the hand center into the right view via stereo calibration to align the right crop, and runs the same model on the right view.
Keeping left-view articulation fixed, we solve for 3D wrist translation via linear least-squares over all $21$ keypoints ($84$ equations), falling back to monocular depth only on truncation or failure.

Upstream POEM-v2~\citep{yang2025poem} triangulates a 3D hand root from multi-view HRNet 2D detections and regresses root-relative $21$ joints and $778$ MANO vertices via a point-embedded transformer before adding back the root offset.
Because its off-the-shelf HRNet detections fail on wide-FOV rectified stereo crops and destabilize unguarded two-view direct linear triangulation (DLT) over the $12.6\,\mathrm{cm}$ baseline, we fine-tune its official checkpoint end-to-end under our 3D hand supervision (\textbf{POEM-v2-FT}) using stereo crops, camera ray embeddings, and DLT 3D reference points, omitting GO since no explicit wrist rotation is output.

\vspace{0.25em}\noindent\textbf{Dynamic HOI baselines.}
For single-view baselines, we run official HOLD~\citep{fan2024hold}, BIGS~\citep{on2025bigs}, and \mbox{MagicHOI}~\citep{wang2025magichoi} on fixed per-clip virtual pinhole crops from the left stream (central RGB on HOT3D; rectified left stereo images on SHOW3D), using the same shared ground-truth modal object masks and SAM~3~\citep{carion2025sam3} hand masks.
For \textbf{Do as I Do (Stereo)}, we feed our shared stereo frontend (MV-SAM3D~\citep{li2026mvsam3d} meshes, Fast-FoundationStereo~\citep{wen2026fast} depth, DROID-SLAM~\citep{teed2021droid} poses, and the matched modal object masks) into the Do as I Do~\citep{paliwal2026do} diffusion tracker to anchor object scale and depth to stereo points.
For its hands, we align the visible hand mesh to the stereo depth map.
On HOT3D, all three Do as I Do variants (Original, Stereo, \mbox{\emph{+~S}}) use official HaWoR weights (trained on HOT3D, hence \emph{In-dom.}).
On SHOW3D, Original uses official HaWoR (\emph{OOD}), while Stereo and \mbox{\emph{+~S}} use a SHOW3D fine-tuned HaWoR-FT checkpoint (unfreezing upper ViT blocks and motion/MANO heads, hence \emph{In-dom.}).
Finally, \textbf{HaMeR-FT (tri.) + FP} pairs HaMeR-FT (tri.) hands with RGB-D FoundationPose~\citep{foundationposewen2024} tracking on the shared frontend.

\section{Additional Qualitative Evaluations}
\label{sec:appendix-qualitative}

\begin{figure*}[p]
  \centering
  {\footnotesize\bfseries (a) HOT3D (Project Aria)}\\[3pt]
  \includegraphics[width=\linewidth]{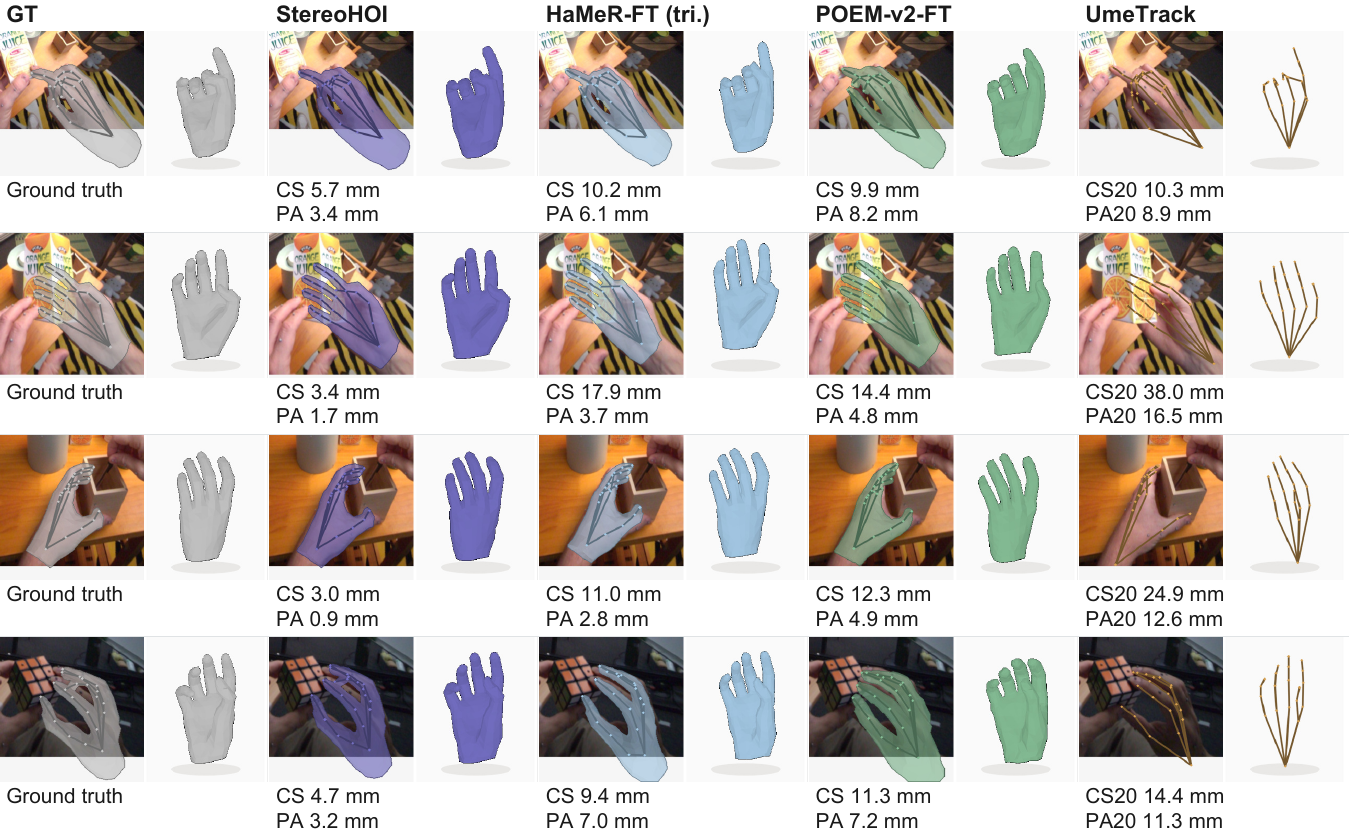}\\[8pt]
  {\footnotesize\bfseries (b) SHOW3D (Meta Quest 3)}\\[3pt]
  \includegraphics[width=\linewidth,trim=0pt 0pt 0pt 256.5pt,clip]{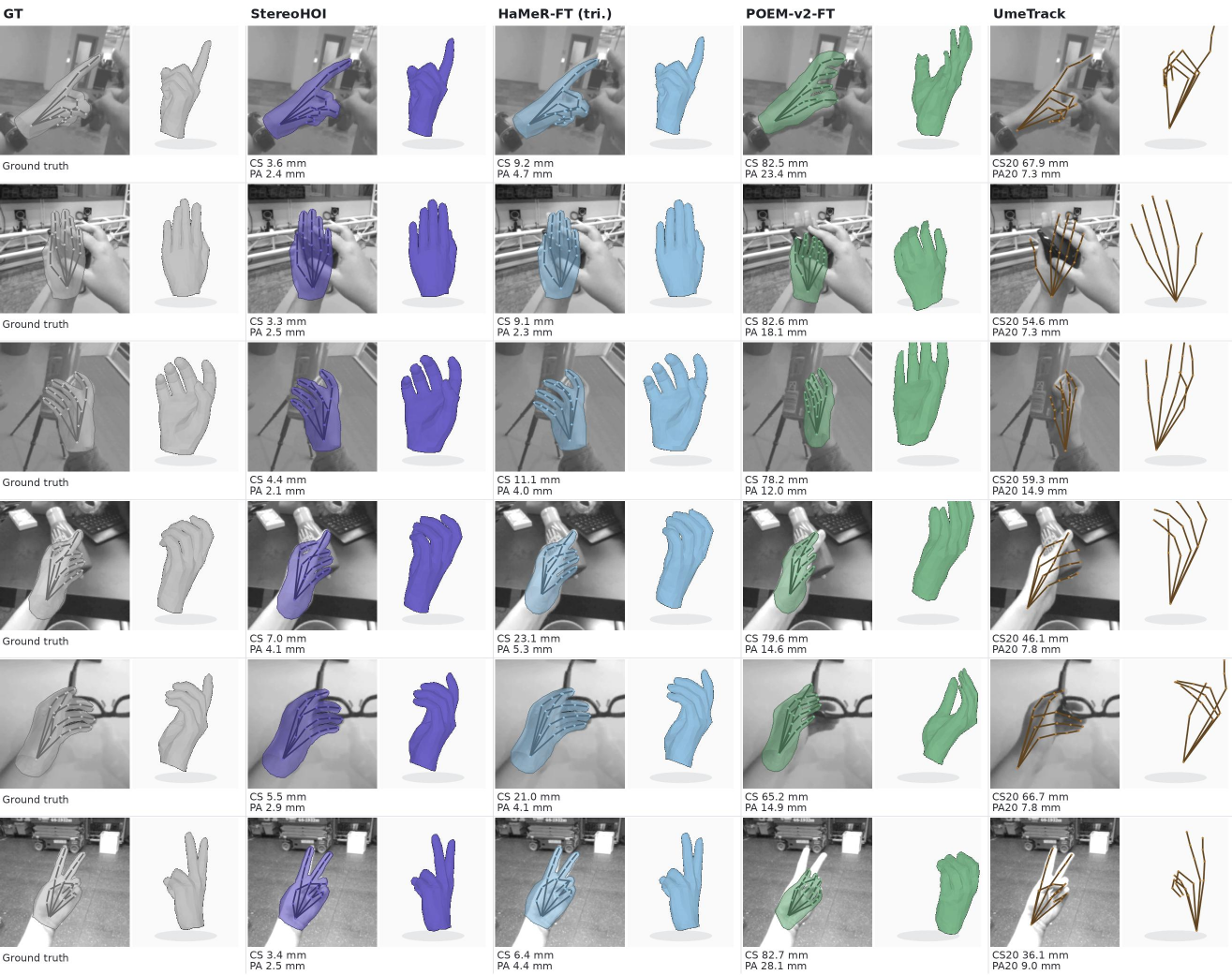}
  \caption{\textbf{Single-frame 3D hand comparison on (a) HOT3D and (b) SHOW3D} against HaMeR-FT (tri.), POEM-v2-FT, and UmeTrack (evaluated on its $20$ shared joints, CS20/PA20).}
  \label{fig:qualitative-single-frame}
\end{figure*}

\begin{figure*}[p]
  \centering
  {\footnotesize\bfseries (a) HOT3D (Project Aria)}\\[3pt]
  \leavevmode\vbox{\offinterlineskip
    \hbox{\includegraphics[width=\linewidth,trim=0pt 308.2pt 0pt 6pt,clip]{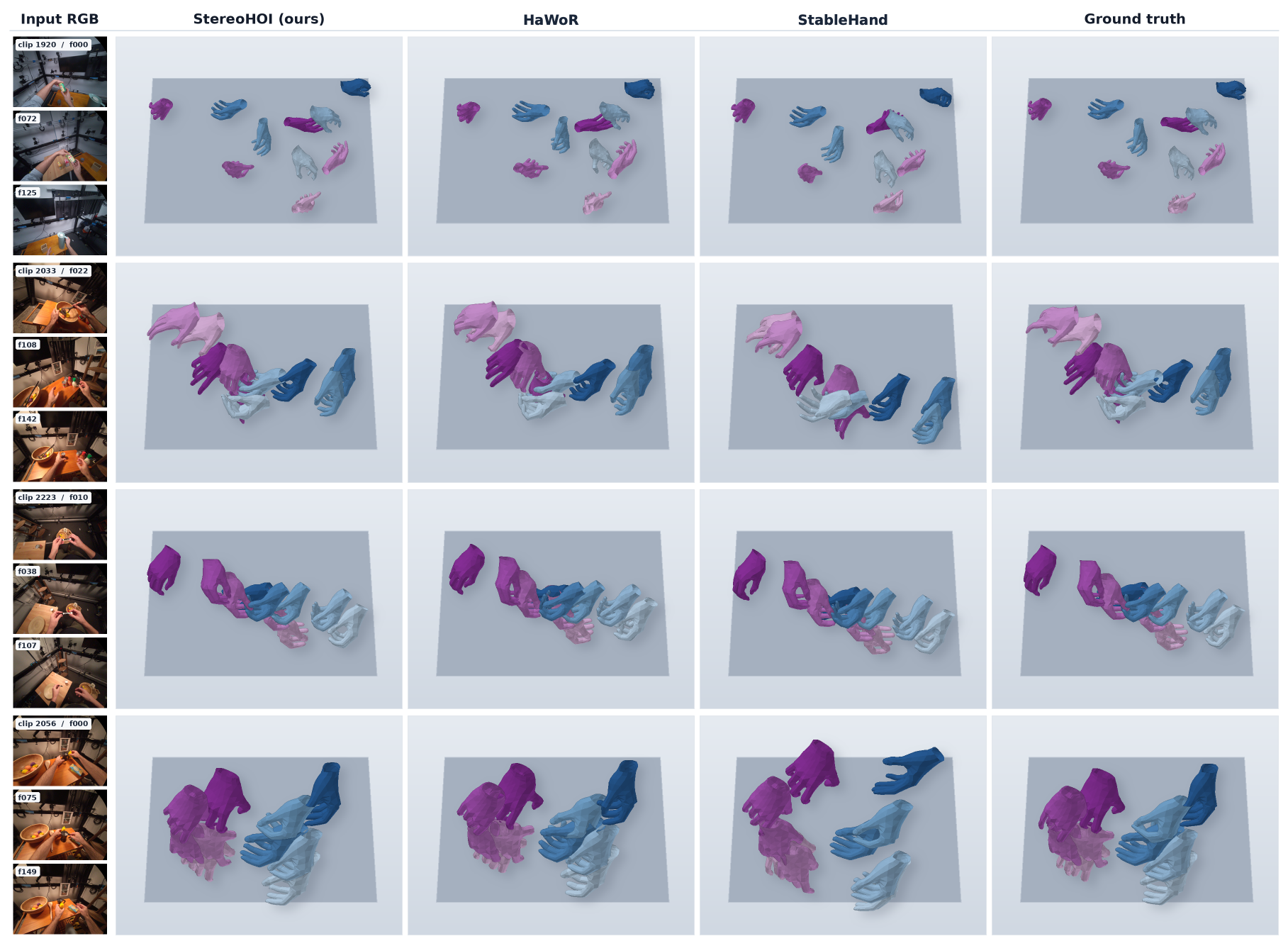}}
    \vskip -2.0pt
    \hbox{\includegraphics[width=\linewidth,trim=0pt 3pt 0pt 481.7pt,clip]{figures/figure6.pdf}}
  }\\[8pt]
  {\footnotesize\bfseries (b) SHOW3D (Meta Quest 3)}\\[3pt]
  \leavevmode\vbox{\offinterlineskip
    \hbox{\includegraphics[width=\linewidth,trim=0pt 315.0pt 0pt 175.0pt,clip]{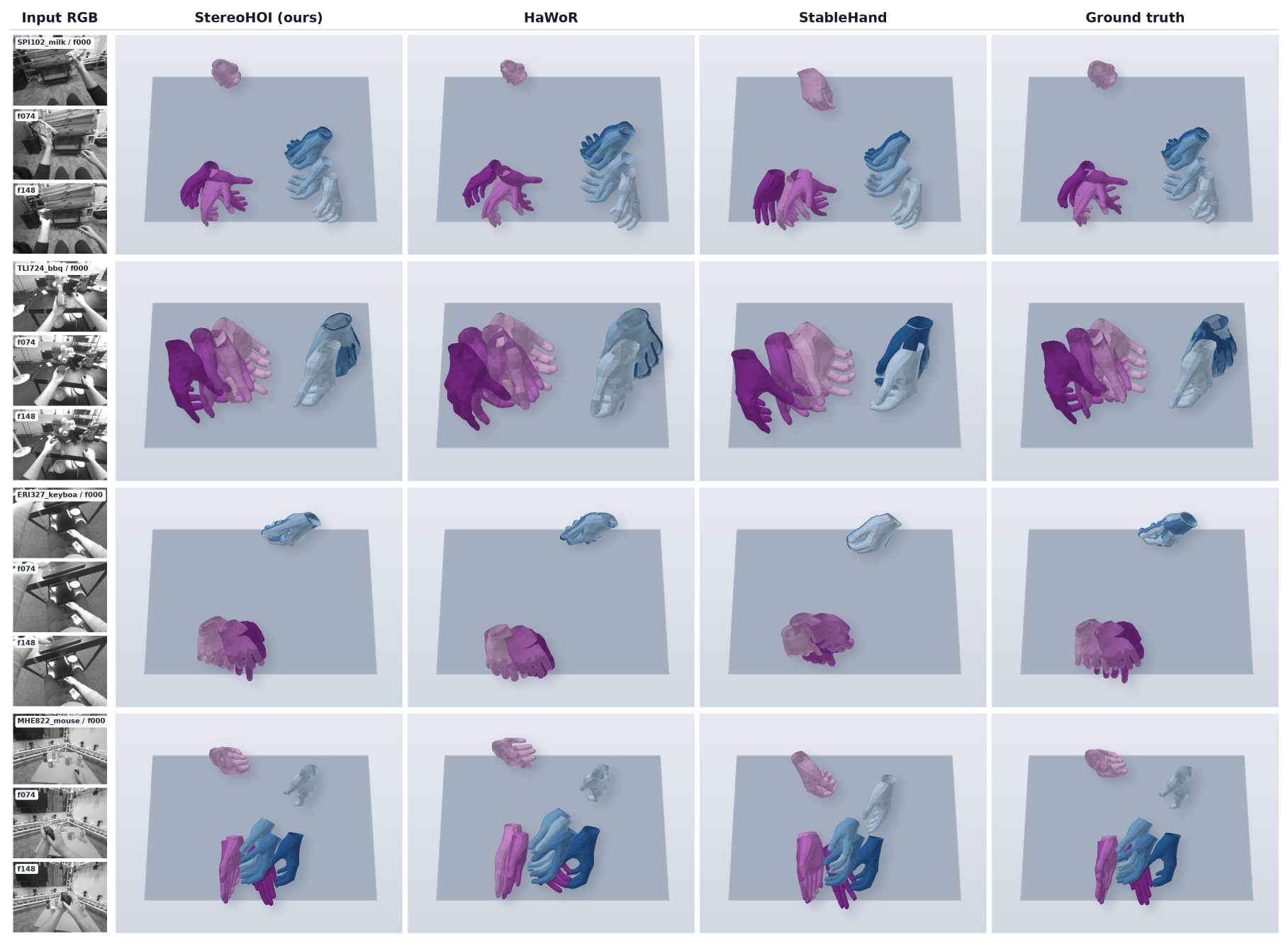}}
    \vskip -2.0pt
    \hbox{\includegraphics[width=\linewidth,trim=0pt 9.0pt 0pt 480.7pt,clip]{figures/figure6_show3d.pdf}}
  }
  \caption{\textbf{Continuous video hand reconstruction on (a) HOT3D and (b) SHOW3D} against temporal baselines HaWoR and StableHand, showing reduced trajectory drift.}
  \label{fig:qualitative-video-comparison}
\end{figure*}

\begin{figure*}[p]
  \centering
  {\footnotesize\bfseries (a) HOT3D (Project Aria)}\\[3pt]
  \leavevmode\vbox{\offinterlineskip
    \hbox{\includegraphics[width=\linewidth,trim=25.5pt 386.9pt 6.6pt 265.1pt,clip]{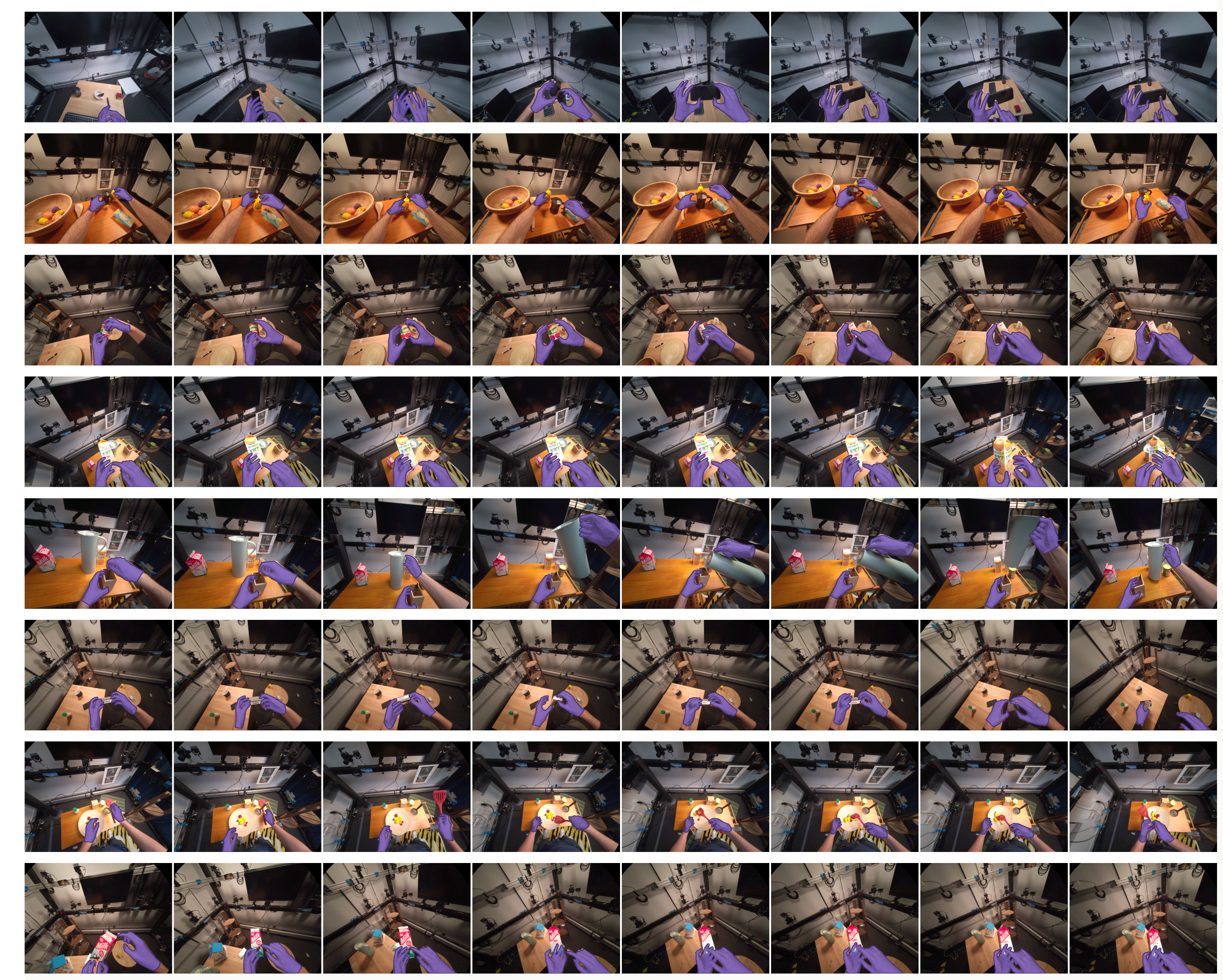}}
    \vskip 2.8pt
    \hbox{\includegraphics[width=\linewidth,trim=25.5pt 7.2pt 6.6pt 771.9pt,clip]{figures/figure7.pdf}}
  }\\[8pt]
  {\footnotesize\bfseries (b) SHOW3D (Meta Quest 3)}\\[3pt]
  \leavevmode\vbox{\offinterlineskip
    \hbox{\includegraphics[width=\linewidth,trim=0pt 446.0pt 0pt 74.4pt,clip]{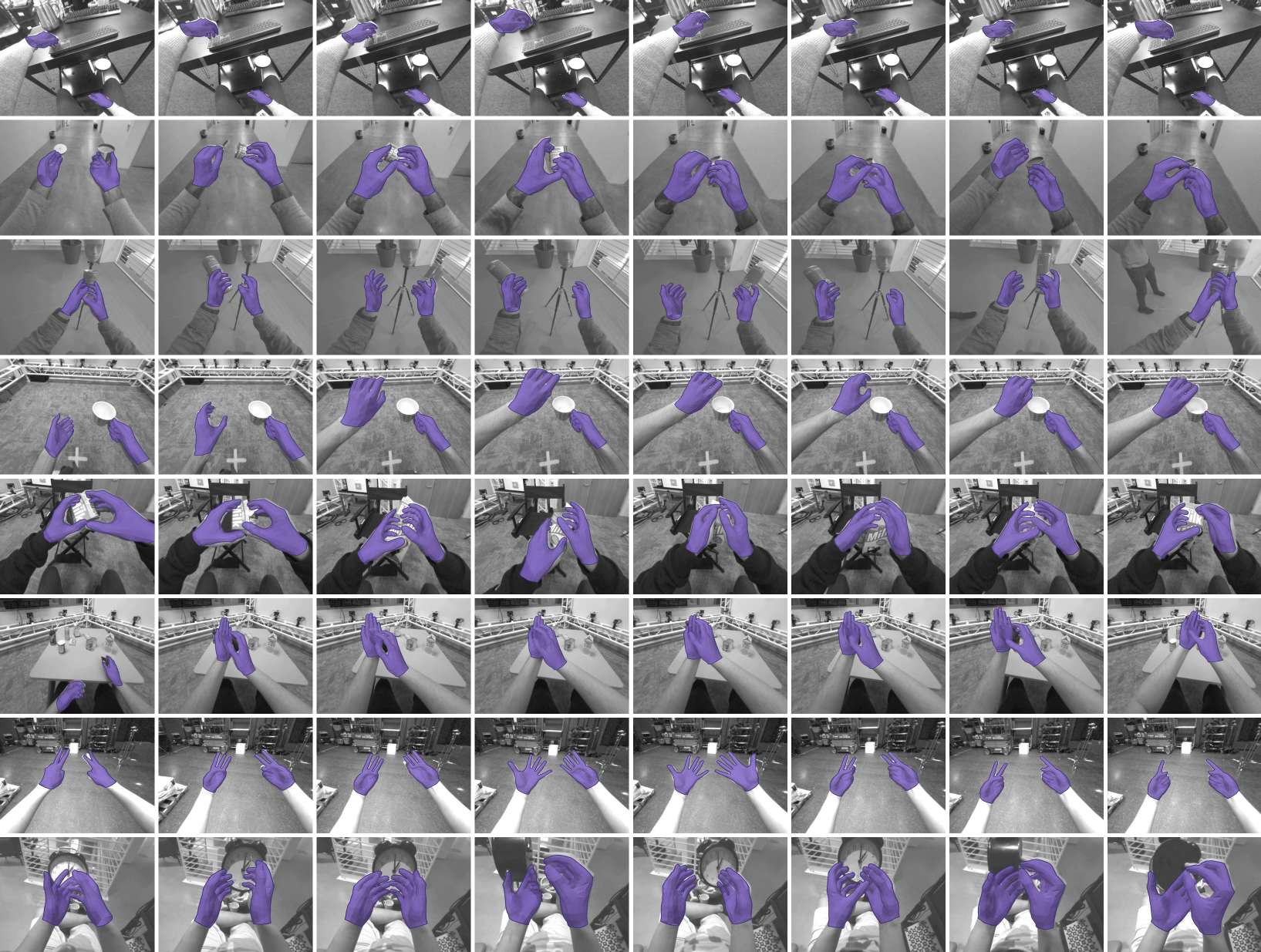}}
    \vskip -0.4pt
    \hbox{\includegraphics[width=\linewidth,trim=0pt 0pt 0pt 298.1pt,clip]{figures/figure7_show3d.pdf}}
  }
  \caption{\textbf{Multi-clip qualitative gallery on (a) HOT3D and (b) SHOW3D} across diverse lighting conditions, hand scales, viewpoints, and rapid manipulation sequences.}
  \label{fig:qualitative-detection-clips}
\end{figure*}

\begin{figure*}[p]
  \centering
  \includegraphics[width=\linewidth]{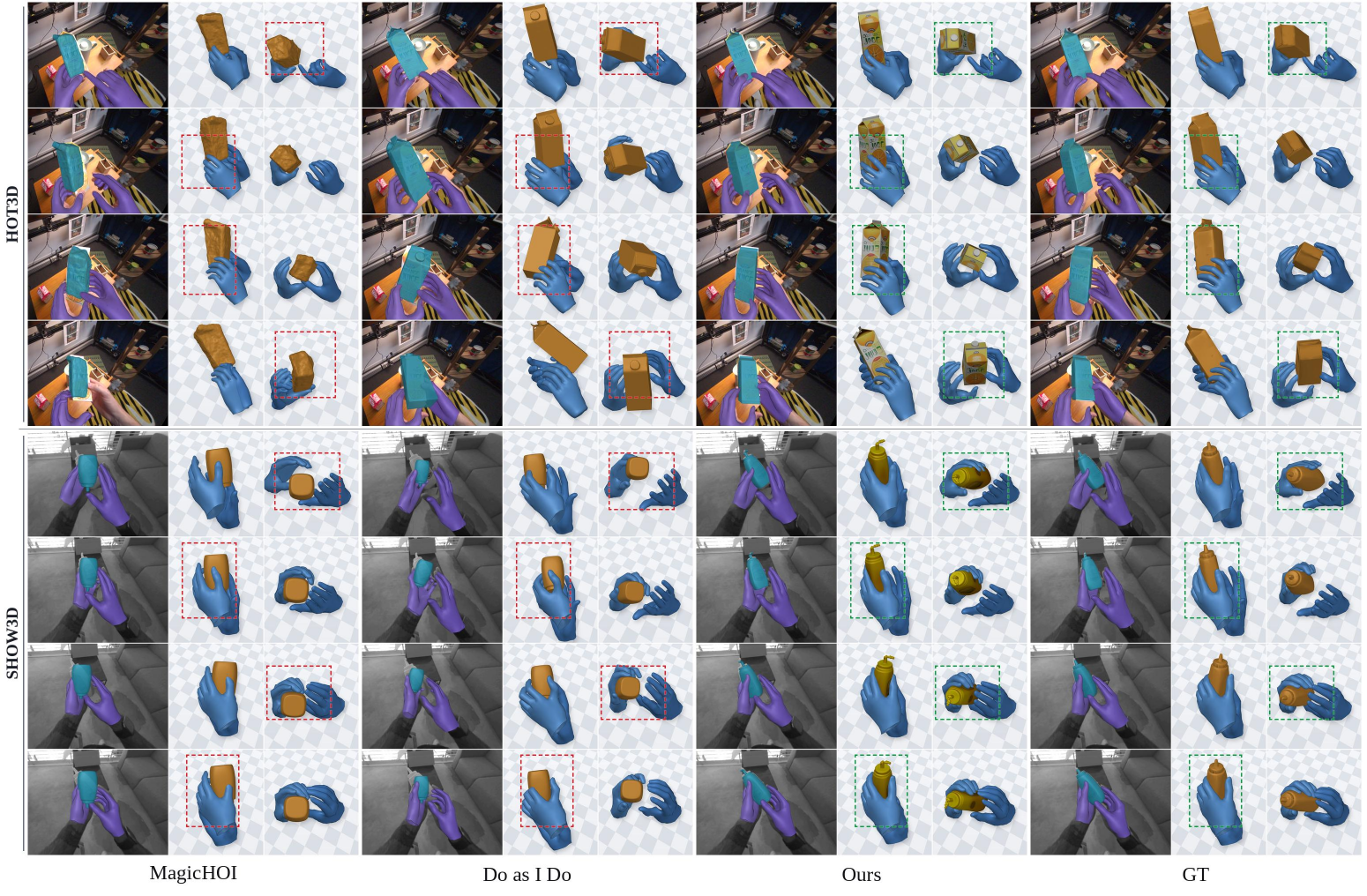}
  \caption{\textbf{Dynamic 3D hand--object interaction and contact comparison} on HOT3D (Clip~2227) and SHOW3D (Clip~9001), comparing our default decoupled pipeline against monocular MagicHOI and Do as I Do, with subtle contact alignment highlighted in dashed insets.}
  \label{fig:qualitative-hoi-physics}
\end{figure*}

\begin{figure*}[p]
  \centering
  \includegraphics[width=\linewidth]{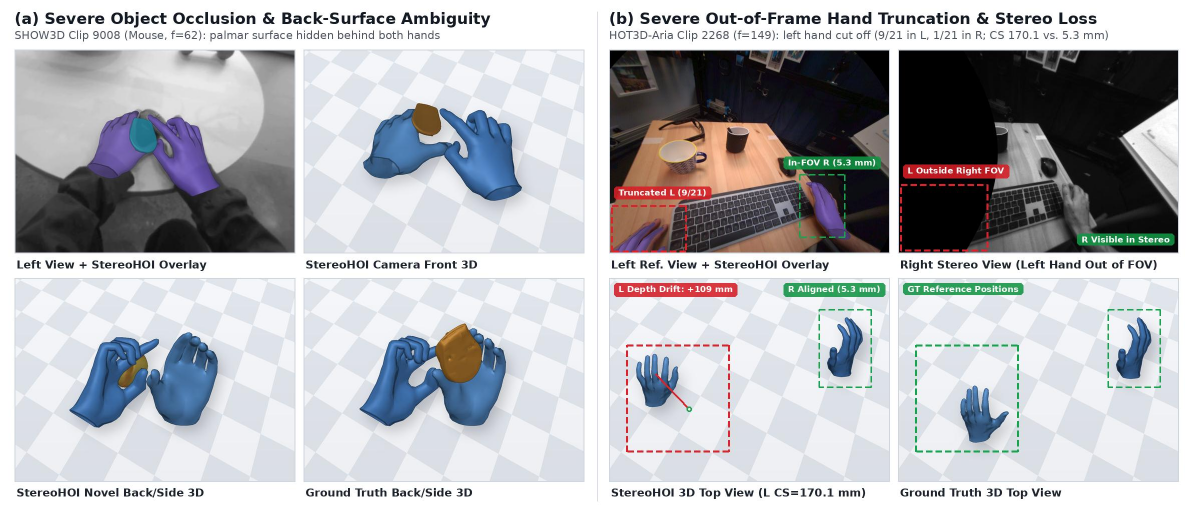}
  \caption{\textbf{Failure mode diagnostics across two regimes:} (a) severe object occlusion leaving the back contact surface unobserved (SHOW3D Clip~9008), and (b) severe out-of-frame hand truncation where the left hand exits the right stereo view and loses disparity cues (HOT3D-Aria Clip~2268, $f{=}149$).}
  \label{fig:qualitative-failures}
\end{figure*}

Figures~\ref{fig:qualitative-single-frame}--\ref{fig:qualitative-failures} show qualitative results on HOT3D and SHOW3D.
In single frames (Figure~\ref{fig:qualitative-single-frame}), HaMeR-FT (tri.), POEM-v2-FT~\citep{yang2025poem}, and UmeTrack often misplace the hand in 3D when fingers are occluded, whereas StereoHOI keeps accurate hand positions and finger poses.
Over full videos (Figures~\ref{fig:qualitative-video-comparison} and~\ref{fig:qualitative-detection-clips}), HaWoR~\citep{potamias2025hawor} and StableHand~\citep{zeng2026stablehand} drift over time, while StereoHOI tracks the hand steadily across diverse grasps and motions.
In dynamic hand--object scenes (Figure~\ref{fig:qualitative-hoi-physics}), our default decoupled pipeline aligns hands and objects more closely than monocular \mbox{MagicHOI} and Do as I Do, with less floating and penetration.
Figure~\ref{fig:qualitative-failures} highlights two remaining failure cases: when an object's hidden back side is hard to judge under heavy occlusion, and when a hand leaves one stereo view so binocular depth is lost.
See our HTML showcase for interactive videos of the optional \emph{+~Joint Hand--Object} refinement (\S\ref{sec:appendix-physics-opt}).

\end{document}